\PassOptionsToPackage{table}{xcolor}
\documentclass{article}
\usepackage{iclr2027_conference,times}

\usepackage{amsmath,amsfonts,bm}

\def\eqref#1{equation~\ref{#1}}

\def\1{\bm{1}}

\DeclareMathAlphabet{\mathsfit}{\encodingdefault}{\sfdefault}{m}{sl}
\SetMathAlphabet{\mathsfit}{bold}{\encodingdefault}{\sfdefault}{bx}{n}

\usepackage[T1]{fontenc}
\usepackage[utf8]{inputenc}
\usepackage{microtype}
\usepackage{inconsolata}
\usepackage{xurl}
\usepackage{url}
\usepackage{amsmath,amssymb}
\usepackage{booktabs}
\usepackage{graphicx}
\usepackage{multirow}
\usepackage{xcolor}
\usepackage{enumitem}
\usepackage{caption}
\usepackage{subcaption}
\usepackage{algorithm}
\usepackage{algpseudocode}
\usepackage[skins,breakable]{tcolorbox}

\definecolor{cosdnavy}{HTML}{15395B}
\definecolor{cosdblue}{HTML}{1C5FA8}
\definecolor{cosdteal}{HTML}{167A72}
\definecolor{cosdslate}{HTML}{4A5968}
\definecolor{cosdbg}{HTML}{F4F7FB}
\definecolor{cosdrow}{HTML}{EAF2FA}
\definecolor{cosdborder}{HTML}{CBD9E8}

\usepackage[colorlinks=true,linkcolor=cosdblue,citecolor=cosdnavy,urlcolor=cosdblue]{hyperref}

\setlist[itemize]{leftmargin=1.4em,itemsep=2pt,topsep=3pt,label=\textcolor{cosdnavy}{\raisebox{0.25ex}{\tiny$\blacksquare$}}}

\newcommand{\sg}{\operatorname{sg}}
\newcommand{\cc}{\cellcolor{cosdrow}}

\newtcolorbox{promptbox}[2][cosdnavy]{%
  enhanced, breakable,
  colback=cosdbg, colframe=#1!40,
  colbacktitle=#1, coltitle=white,
  fonttitle=\bfseries\small, title=#2,
  arc=3pt, boxrule=0.55pt,
  left=9pt, right=9pt, top=6pt, bottom=6pt,
  toptitle=3.5pt, bottomtitle=3.5pt,
  before skip=7pt, after skip=8pt,
  fontupper=\small\ttfamily
}

\newtcbox{\linkpill}{
  on line, enhanced,
  colback=cosdbg, colframe=cosdborder,
  arc=3.5pt, boxrule=0.55pt,
  left=7pt, right=7pt, top=2.5pt, bottom=2.5pt,
  boxsep=0pt
}

\iclrfinalcopy
\fancypagestyle{firstpage}{%
  \fancyhf{}%
  \fancyhead[L]{\raisebox{-0.22\height}{\includegraphics[height=13pt]{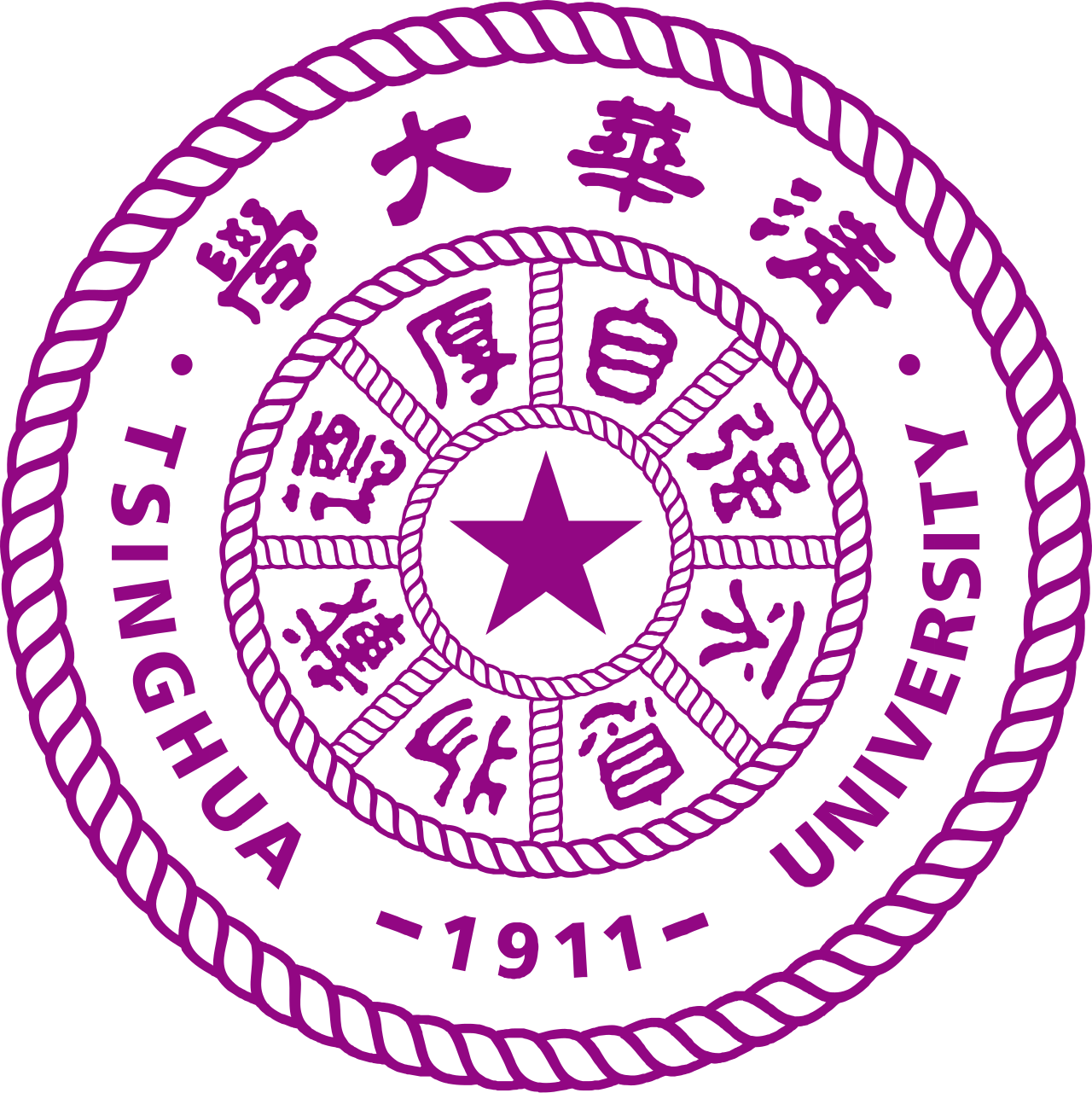}}\hspace{5pt}\textcolor{cosdnavy}{\small\textbf{Tsinghua University}}}%
  \fancyhead[R]{\raisebox{-0.22\height}{\includegraphics[height=13pt]{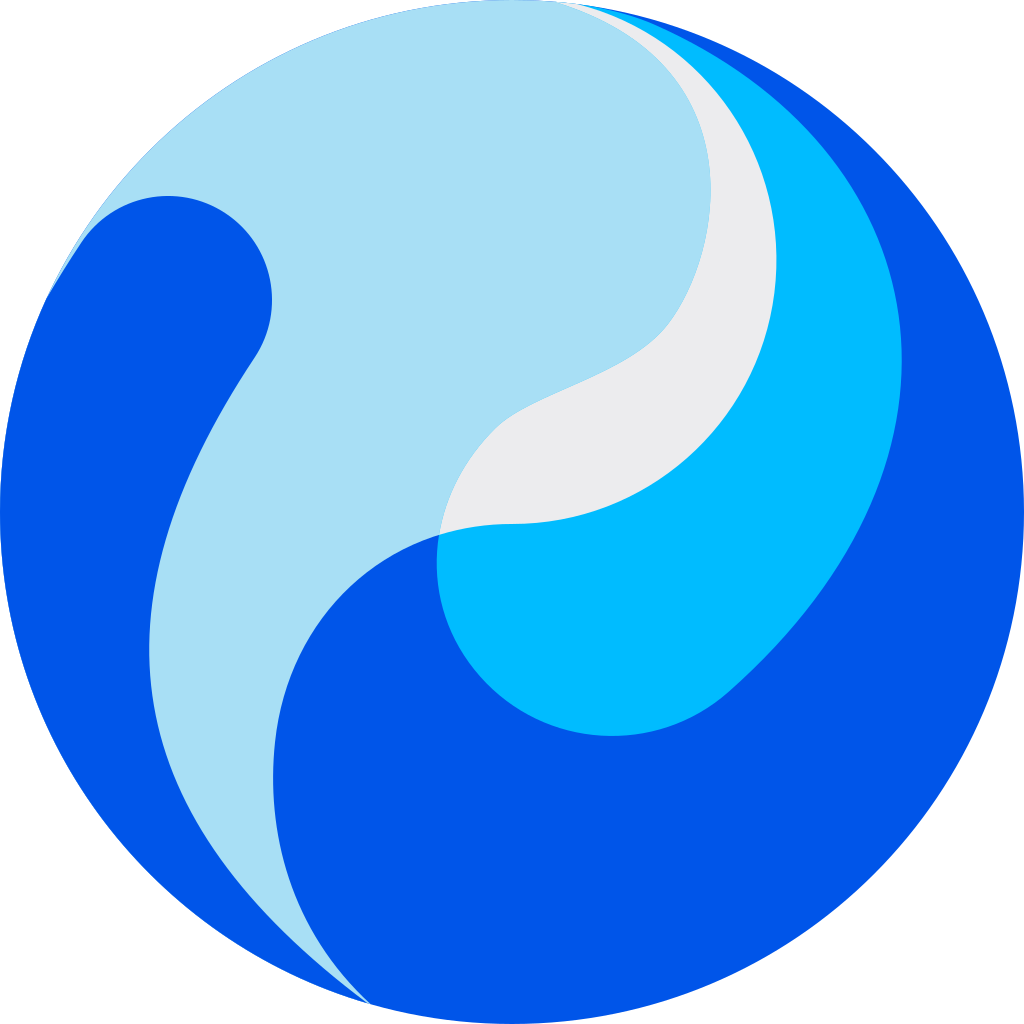}}\hspace{5pt}\textcolor{cosdnavy}{\small\textbf{Tencent Hunyuan}}}%
  \fancyfoot[C]{\small\color{cosdslate}\thepage}%
  \renewcommand{\headrulewidth}{0.8pt}%
  \renewcommand{\headrule}{\hbox to\headwidth{\color{cosdnavy!35}\leaders\hrule height \headrulewidth\hfill}}%
}

\renewcommand{\headrulewidth}{0.5pt}
\renewcommand{\headrule}{\hbox to\headwidth{\color{cosdnavy!25}\leaders\hrule height \headrulewidth\hfill}}

\makeatletter
\def\@maketitle{%
  \vbox{\hsize\textwidth
    \vskip 0.08in
    \centering
    {\fontsize{18}{22.5}\selectfont\bfseries\color{cosdnavy}\@title\par}
    \vskip 9pt
    {\color{cosdblue!45}\rule{0.18\textwidth}{1.2pt}\par}
    \vskip 11pt
    {\normalsize \@author\par}
    \vskip 10pt
  }%
}

\renewenvironment{abstract}{%
  \begin{tcolorbox}[
    enhanced,
    colback=cosdbg,
    colframe=cosdborder,
    borderline west={2.4pt}{0pt}{cosdnavy},
    arc=4pt,
    boxrule=0.55pt,
    left=13pt, right=13pt, top=10pt, bottom=10pt,
    before skip=4pt, after skip=12pt
  ]
  \setlength{\parindent}{0pt}%
  {\normalsize\bfseries\color{cosdnavy}Abstract}\vspace{4pt}\par\small\ignorespaces
}{%
  \end{tcolorbox}
}

\def\section{\@startsection{section}{1}{\z@}{-2.2ex plus -0.5ex minus -.2ex}{1.2ex plus 0.3ex minus 0.2ex}{\large\bfseries\color{cosdnavy}\raggedright}}
\def\subsection{\@startsection{subsection}{2}{\z@}{-1.8ex plus -0.5ex minus -.2ex}{0.7ex plus 0.2ex}{\normalsize\bfseries\color{cosdnavy!90}\raggedright}}
\def\subsubsection{\@startsection{subsubsection}{3}{\z@}{-1.5ex plus -0.5ex minus -.2ex}{0.5ex plus 0.2ex}{\normalsize\bfseries\color{cosdslate}\raggedright}}
\def\paragraph{\@startsection{paragraph}{4}{\z@}{1.4ex plus 0.4ex minus 0.2ex}{-1em}{\normalsize\bfseries\color{cosdnavy!85!black}}}
\makeatother

\title{Contrastive Self-Distillation from User Feedback}

\author{%
\textbf{Changyue Wang$^{1}$\thanks{This work was done during an internship at Tencent Hunyuan.}\hspace{0.35em}, Qingyao Ai$^{1}$\thanks{Corresponding author.}\hspace{0.35em}, Mo Yu$^{2}$, Blaze Chen$^{2}$,} \\[2pt]
\textbf{Weihang Su$^{1}$, Min Zhang$^{1}$, Yiqun Liu$^{1}$} \\[5pt]
\textnormal{\small $^1$Department of Computer Science and Technology, Tsinghua University \quad $^2$Tencent Hunyuan} \\[2pt]
\textnormal{\small\texttt{\color{cosdslate}cy-wang24@mails.tsinghua.edu.cn, aiqy@tsinghua.edu.cn}} \\[7pt]
\linkpill{\small\raisebox{-0.2\height}{\includegraphics[height=9.5pt]{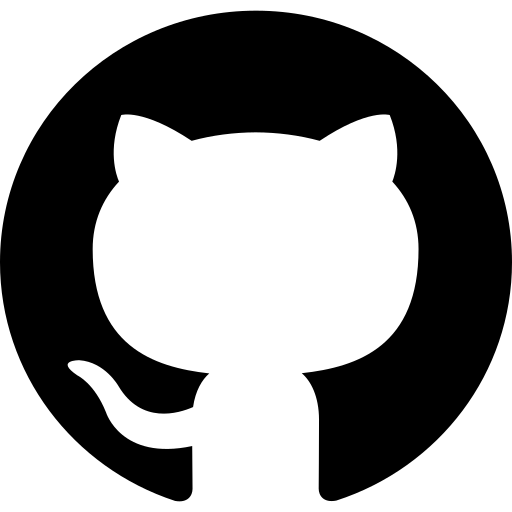}}\hspace{4pt}\href{https://github.com/bebr2/CoSD}{\texttt{github.com/bebr2/CoSD}}}
}

\begin{document}

\maketitle
\thispagestyle{firstpage}

\begin{abstract}
Large language models deployed in production generate a large volume of real interactions with users. Users rarely provide explicit scores for responses, but they often correct errors, clarify requirements, or express dissatisfaction through follow-up messages, making subsequent user messages a cheap yet rich learning signal.
A class of self-distillation methods, such as SDPO, uses the next user message as hindsight evidence. After reading it, the model re-scores the preceding response, and the resulting token-level score change is distilled back into the model. Although distilling this score change can yield strong empirical gains, we show that the change itself contains a systematic confound: even empty templates or unrelated messages induce sizable, response-dependent score shifts.
Directly distilling the full score change therefore writes this component into the update as well, which is unrelated to the current feedback.
Theoretically, we show that this component is independent of the message and enters the score additively, so it cancels when the scores under the real message are contrasted with those under randomly sampled reference messages, without having to estimate it.
Building on this result, we propose CoSD (Contrastive Self-Distillation), which distills how much more the real message shifts the model's scores than a few reference messages sampled from other interactions, requiring no external reward model, preference annotations, or additional generation.
Furthermore, CoSD allows cross-session user history to inform how the current message is interpreted. Since message-independent effects of the shared context cancel in the contrast, all branches can condition on the user's history without distilling the user-dependent normalization it introduces.
Extensive experiments across multiple backbone models, two real-world interaction corpora, and both on- and off-policy training show that CoSD improves over the initial model and outperforms SDPO.
\end{abstract}

\section{Introduction}
\label{sec:intro}

Large language models (LLMs) deployed in production generate a large volume of user interactions.
Users rarely provide explicit scores for the responses, but their follow-up messages may correct errors, request different styles, or relay execution outcomes, making these messages a cheap yet informative learning signal that requires no human annotation.
Self-distillation provides a direct way to exploit this.
SDPO \citep{hübotter2026reinforcementlearningselfdistillation, buening2026aligninglanguagemodelsuser} compares the LLM's token log-probabilities on the original response before and after reading the follow-up message, and distills the difference back into the policy as an advantage.
The entire process relies solely on the model itself, requires no preference pairs or reward model, and can operate directly on deployment logs.

However, the score change after reading a message does not arise entirely from its content.
We find even an empty feedback template produces a response-varying score shift, and that filling in unrelated messages from other interactions yields shifts of comparable magnitude to the real follow-up.
After the empty-template shift is subtracted, each reply retains a residual shift. This residual is not noise, since two disjoint sets of reference messages reproduce it almost exactly reply by reply, and it varies across replies, so no single constant removes it.
Directly distilling the full score therefore writes a message-independent part into the update alongside the actual feedback signal.

Based on this observation, we propose CoSD (\textbf{\underline{Co}}ntrastive \textbf{\underline{S}}elf-\textbf{\underline{D}}istillation), which replaces the comparison target.
Instead of comparing the real-message score against the original policy, CoSD compares it against scores under several reference messages sampled from other interactions with length matching.
Since both branches share the response and the template, any additive term that does not depend on the message content cancels exactly without having to be estimated, leaving only the difference introduced by the real message relative to the reference background.
Like SDPO, this method still requires no reward model, preference annotation, or additional generation.

The contrastive construction also enables safely incorporating the user's cross-session history.
In real deployments, the same user often has multiple sessions whose records are informative for interpreting the current feedback, but in SDPO the history simply becomes part of the message-independent background that is distilled along with the feedback (Section~\ref{sec:method-history}).
In CoSD the history occupies the same position in all branches, so whatever it contributes to that background cancels, and only its effect on how the current message is read remains.
This lets the model judge feedback meaning with richer user context during training, while deployment does not require this history.

We validate this design at three levels.
On two real-world log corpora and multiple backbone models, CoSD improves the initial model on the judge-based metrics in nearly all settings, whereas SDPO sometimes degrades or collapses.
Learning from logs is off-policy; with a simulated user, we also train on-policy, on responses generated by the model being updated, and CoSD outperforms SDPO in both settings.
When every real message is replaced with an unrelated one, CoSD stays at the initial model while SDPO collapses. Messages that carry no information about the response and resemble the reference messages leave CoSD's update near zero.
Our contributions are as follows:
\begin{itemize}
    \item We identify a message-independent and reproducible component in the feedback-driven self-distillation signal, and provide a theoretical account under a user utterance model.
    \item We propose CoSD, which cancels this by comparing real versus reference message, and show that the contrastive form enables safe incorporation of cross-session user history.
    \item Across real-world logs and on- and off-policy training with a simulated user, CoSD yields clear improvements over SDPO and in some settings outperforms methods that use additional generation or an external reward model (Appendix~\ref{app:rm}).
\end{itemize}

\section{Related Work}
\label{sec:related}

\subsection{Self-Distillation for Large Language Models}
\label{sec:related-sd}

Context-based self-distillation uses the model's own enhanced performance under additional information as a training signal.
Context distillation \citep{snell2022learningdistillingcontext} and on-policy distillation \citep{agarwal2024gkd} establish the foundations.
Recent work lets the model serve as both teacher and student under different contexts, splitting into two lines by the type of privileged information.
The first conditions the teacher on correct answers or demonstrations \citep{zhao2026selfdistilledreasoneronpolicyselfdistillation, shenfeld2026selfdistillationenablescontinuallearning}.
The second uses feedback obtained after the response is produced.
SDPO distills feedback-conditioned scores back into the policy \citep{hübotter2026reinforcementlearningselfdistillation}, and subsequent work extends this to natural user follow-up messages in deployment logs \citep{buening2026aligninglanguagemodelsuser}.
We keep this scenario but change what the feedback-conditioned score is compared against.
While CREDIT (Contrastive Reward from Distillation) \citep{shen2026genericcorrelationinputspecificcredit} contrasts teacher scores across different input prompts for a fixed response and feedback in verifiable domains, CoSD keeps the input and response fixed and contrasts across follow-up messages (Appendix~\ref{app:input-axis}).

\subsection{Learning from User Feedback}
\label{sec:related-feedback}

The classical path from human feedback to policy improvement trains a reward model on human comparisons and optimizes via reinforcement learning \citep{ouyang2022instructgpt}.
More recent methods leverage the follow-up messages users produce naturally.
One approach trains reward models from in-the-wild feedback \citep{peng2026wildrewardlearningrewardmodels}.
Another constructs preference data by extracting feedback polarity \citep{donyehiya2025naturallyoccurringfeedbackcommon}, inducing user preferences from conversations \citep{wildfeedback}, or combining feedback-guided rewriting with user-conditioned reward modeling \citep{jin2025erarealworldhumaninteraction}.
A third preserves the linguistic content of feedback, using it to condition generation \citep{chainofhindsight} or to filter rewrites for imitation learning \citep{scheurer2024traininglanguagemodelslanguage}, though feedback reliability as a training signal varies across tasks \citep{liu-etal-2025-user}.
Recent work also studies continual improvement of deployed LLM systems from user interaction logs, including standardized benchmarks for feedback-driven continual learning \citep{ai2026memorybench} and log-based self-refinement frameworks that distill interaction logs into structured rules and preference pairs \citep{wang2026improvelargelanguagemodel} (compared in Appendix~\ref{app:rm}).
SDPO applied to user interactions takes a different route, directly using raw follow-up messages to construct per-token self-distillation signals on the original response without additional generation or explicit label extraction.

\begin{figure}[t]
  \centering
  \includegraphics[width=\linewidth]{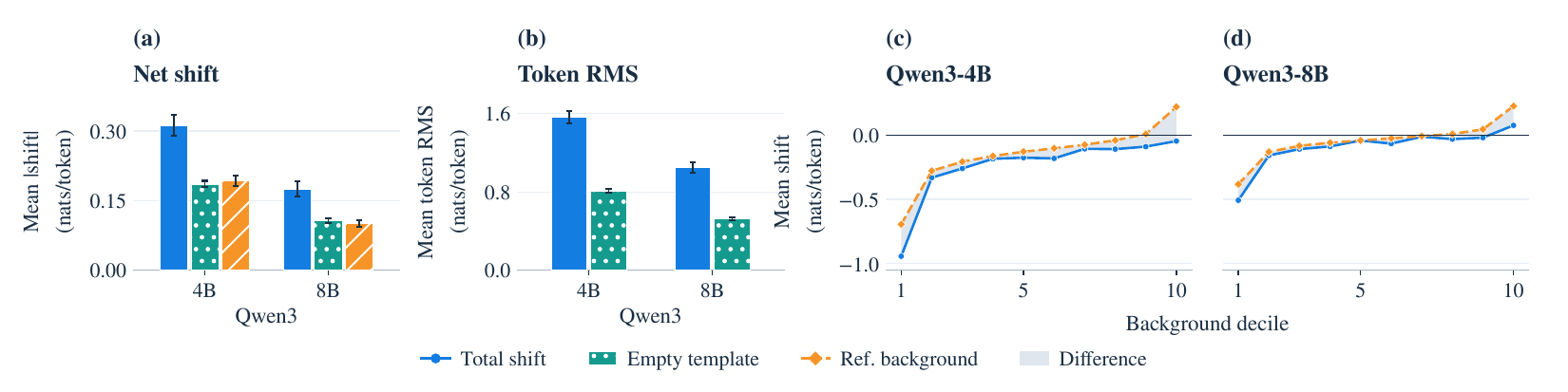}
  \caption{Score shifts relative to empty template and reference background (2{,}000 WildChat replies per model, 25 references each). (a) Mean absolute reply-level shift. (b) Mean per-reply token RMS. (c,d) Signed means by decile of reference background; shading marks total shift minus background.}
  \label{fig:pre-main}
\end{figure}

\section{Preliminary Study}
\label{sec:prelim}

In this section, we first define the learning scenario and the SDPO, and then present measurements showing that the resulting training signal contains a sizeable message-independent component.

\subsection{Setting and SDPO}
\label{sec:prelim-setting}

Each record in a post-deployment dialogue log is an interaction $(u, x, y, o)$, where user $u$ receives response $y = (y_1, \dots, y_L)$ in dialogue context $x$ and sends the next message $o$.
We write $o^+$ for the message paired with $y$, and $\mathcal{D}$ for the training set.
The response $y$ may come from a different model, making the setting off-policy.
The same user often appears across sessions.
We write $H$ for user $u$'s messages from other sessions and define the user context as $c := (H, x)$.

SDPO uses a fixed prompt template $T(\cdot)$ to let the model re-score $y$ after reading the follow-up.
The token-level advantage is the score difference before and after reading the message:
\begin{equation}
    V_t(o) := s_t(o) - s_t^{\varnothing},
    \label{eq:sdpo-advantage}
\end{equation}
where $s_t(o) := \log \pi_{\bar\theta}(y_t \mid c, T(o), y_{<t})$ and $s_t^{\varnothing} := \log \pi_{\bar\theta}(y_t \mid c, y_{<t})$.
The teacher $\pi_{\bar\theta}$ shares parameters with $\pi_\theta$ but receives no gradients.
$V_t(o^+)$ serves as the training coefficient on $\log\pi_\theta(y_t\mid c,y_{<t})$, pushing tokens with positive advantage up and those with negative advantage down.
The training loss is a weighted log-likelihood $\mathcal{L}(\theta) = -\mathbb{E}_{\mathcal{D}}[(1/L)\sum\nolimits_t \sg[V_t(o^+)] \log\pi_\theta(y_t\mid c,y_{<t})]$, where $\sg[\cdot]$ denotes stop-gradient.

The two conditions in Eq.~\ref{eq:sdpo-advantage} differ simultaneously in whether the model has entered the feedback-reading context and in what the message says.
Since the baseline is the score without any message, the \emph{entire} change enters the training signal, including any component independent of message content.
We measure this component with two probes.
Fixing $(c, y)$ and the template, we score $y$ under the empty template $T(\varnothing)$ to isolate the template's own effect, and under unrelated messages $o^-$ drawn from other interactions to reveal message-independent shifts beyond the template.

\subsection{Measurements}
\label{sec:prelim-preexp}

Two models (Qwen3-4B and Qwen3-8B~\citep{yang2025qwen3technicalreport}) score the same 2{,}000 logged replies sampled from WildChat~\citep{wildchat} under three conditions: the real follow-up, the empty template, and the mean over 25 length-matched reference messages, each relative to the no-template baseline.
We report the reply-level mean advantage $(1/L)\sum\nolimits_t V_t(o)$ (average over tokens).

\paragraph{The background is large and varies with the response.}
Figure~\ref{fig:pre-main}(a) shows that the reference background and the empty template each produce a mean absolute shift that is a substantial fraction of the real-message shift.
Much of the score change SDPO distills can therefore be reproduced without seeing the actual feedback.
Since positive and negative token shifts can cancel within a reply, Figure~\ref{fig:pre-main}(b) also reports the per-reply token RMS (root mean square); the empty template alone reaches roughly half the token-level magnitude of the real message.
Figure~\ref{fig:pre-main}(c,d) sorts replies into deciles by their signed reference background.
The total shift tracks the background across deciles, and the shaded gap between them is the message-specific part.
The message-independent component is thus not a fixed offset but varies systematically with the response.

\begin{figure}[t]
  \centering
  \begin{minipage}[t]{0.48\textwidth}
    \centering
    \includegraphics[width=\linewidth]{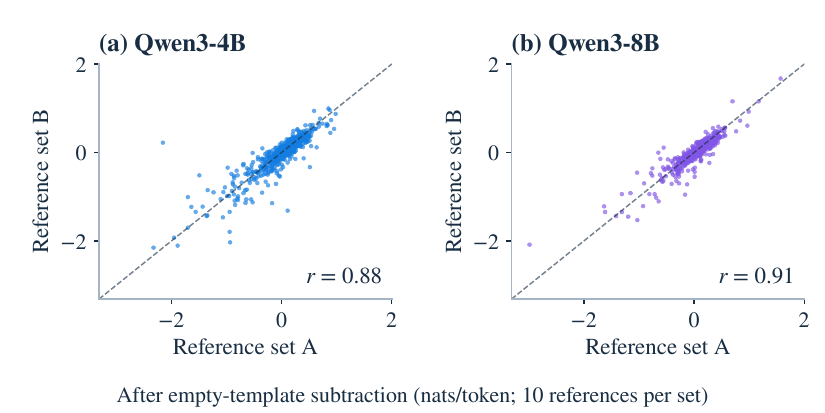}
  \end{minipage}\hfill
  \begin{minipage}[t]{0.48\textwidth}
    \centering
    \includegraphics[width=\linewidth]{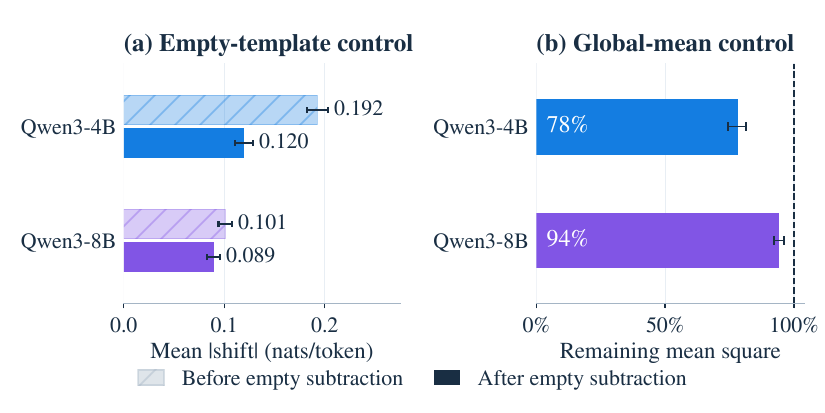}
  \end{minipage}
  \caption{\textbf{Left}: repeatability of reference shifts after empty-template subtraction (two disjoint blocks of 10 references). \textbf{Right}: (a) mean absolute reference shift before/after empty-template subtraction; (b) background mean square remaining after global-mean centering.}
  \label{fig:pre-repeat-ctrl}
\end{figure}

\paragraph{The residual is reproducible and not a constant.}
Subtracting the empty-template shift from the background leaves a residual whose mean absolute magnitude is of the same order as the background itself (Figure~\ref{fig:pre-repeat-ctrl}, right, panel a).
This residual is reproducible: two disjoint blocks of ten reference messages yield per-reply Pearson correlations of 0.88 and 0.91 (Figure~\ref{fig:pre-repeat-ctrl}, left).
In contrast, subtracting a single global mean from the background removes only 22\% (4B) and 6\% (8B) of its mean square (Figure~\ref{fig:pre-repeat-ctrl}, right, panel b).
Most of the background therefore varies across replies, motivating a per-reply, message-level contrast (Section~\ref{sec:method}).
Consistently, replacing SDPO's no-message baseline with the empty-template score in training does not help (Table~\ref{tab:ablation}).

\section{CoSD: Contrastive Self-Distillation}
\label{sec:method}

In this section, we explain the origin of the message-independent component found in Section~\ref{sec:prelim-preexp} (Section~\ref{sec:method-decomp}), cancel it with CoSD (Section~\ref{sec:method-objective}), add cross-session user history (Section~\ref{sec:method-history}), and discuss the design (Section~\ref{sec:method-impl}).

\subsection{Decomposition of Feedback-Conditioned Scores}
\label{sec:method-decomp}

\paragraph{User utterance model.}
Section~\ref{sec:prelim-preexp} established the component empirically, which we formalize here.
Under an ideal teacher, the message-independent part of the SDPO signal is the log-normalizer of the user utterance model, $-\log Z(c,y)$.
Following \citet{buening2026aligninglanguagemodelsuser}, who extend the maximum-entropy perspective of \citet{hübotter2026reinforcementlearningselfdistillation} to user interactions, we write the compatibility likelihood of the templated message $T(o)$ given response $y$ in the Boltzmann form:
\begin{equation}
    p(T(o) \mid c, y) = \exp r(o; c, y)\, /\, Z(c, y), \qquad Z(c, y) := \textstyle\sum\nolimits_{o'} \exp r(o'; c, y),
    \label{eq:utterance}
\end{equation}
where $r(o; c, y)$ is the unnormalized compatibility score between $o$ and $y$, and $Z(c,y)$ is the normalizing constant.
Taking logarithms, $\log p(T(o) \mid c, y) = r(o; c, y) - \log Z(c, y)$.
The split between $r$ and $\log Z$ has a free additive constant in $(c,y)$ that does not affect the distribution.
All conclusions below use only that $\log Z(c,y)$ does not depend on $o$ and are invariant to this choice (Appendix~\ref{app:derivations}).

\paragraph{Ideal teacher.}
Since $T(o)$ instructs the model to use the future user message to guide its answer, the ideal teacher infers the user's intent from $T(o)$ and reweights $\pi(y \mid c)$ accordingly:
\begin{equation}
    \log\pi(y \mid c, T(o)) = \log\pi(y \mid c) + \log p(T(o) \mid c, y) - \log p(T(o) \mid c),
    \label{eq:teacher}
\end{equation}
where $p(T(o) \mid c) := \sum\nolimits_{y'} \pi(y' \mid c)\, p(T(o) \mid c, y')$.

\paragraph{Three terms of the SDPO signal.}
The decomposition is stated at sequence level. Writing $V(o) := \sum\nolimits_t V_t(o)$ and $\kappa(c,o) := -\log p(T(o)\mid c)$, substituting Eq.~\ref{eq:teacher} and expanding $\log p$ via Eq.~\ref{eq:utterance} gives:
\begin{equation}
    V(o^+) = \underbrace{r(o^+; c, y)}_{\text{(i) depends on } o^+ \text{ and } y}
    \;\underbrace{- \log Z(c, y)}_{\text{(ii) depends only on } y}
    \;+ \underbrace{\kappa(c, o^+)}_{\text{(iii) constant in } y}.
    \label{eq:three-terms}
\end{equation}
Term (i) captures how well the response aligns with the guidance in $T(o^+)$.
Term (iii) depends only on $o^+$ and is constant with respect to $y$.
Term (ii) depends only on $y$, not the message, yet it varies across responses and is therefore optimized as if it were a reward, regardless of what the user actually said.

\paragraph{Reference background and template term.}
Applying the same decomposition to a reference message $o^- \sim Q$ gives:
\begin{equation}
    V(o^-) = r(o^-; c, y) - \log Z(c, y) + \kappa(c, o^-).
    \label{eq:ref-decomp}
\end{equation}
Taking the expectation over $Q$ leaves $-\log Z(c,y)$ untouched, since it does not depend on the message.
Since shifting $r$ by a function of $(c,y)$ shifts $\log Z(c,y)$ equally, the identifiable object is the reference background $b_Q(c,y) := \mathbb{E}_{o^-\sim Q}[V(o^-)]$, which is the quantity measured in Section~\ref{sec:prelim-preexp} (Appendix~\ref{app:zeropoint}).
Any further additive term that does not depend on the message (e.g., from the actual teacher deviating from Eq.~\ref{eq:teacher}) appears identically in $V(o^+)$ and $V(o^-)$ and is handled the same way.

\subsection{The Contrastive Self-Distillation Objective}
\label{sec:method-objective}

CoSD shares the same loss as SDPO but replaces the advantage.
We define the reference distribution $Q(\cdot \mid c, \ell)$ as the distribution of follow-up messages from other interactions in the training corpus, filtered to match the length $\ell = |o^+|$ of the real message. The writers of these messages have not seen the current response $y$.
Sampling $o_1^-, \dots, o_k^- \overset{\text{iid}}{\sim} Q(\cdot \mid c, |o^+|)$, the CoSD advantage is:
\begin{equation}
    \widehat{C}_t := s_t(o^+) - (1/k)\textstyle\sum\nolimits_{j=1}^{k} s_t(o_j^-).
    \label{eq:cosd-advantage}
\end{equation}
The training loss is:
\begin{equation}
    \mathcal{L}(\theta) = -\,\mathbb{E}_{(c,y,o^+) \sim \mathcal{D}} \bigl[ (1/L) \textstyle\sum\nolimits_{t=1}^{L} \sg[\widehat{C}_t] \, \log \pi_\theta(y_t \mid c, y_{<t}) \bigr],
    \label{eq:cosd-loss}
\end{equation}
where $L$ is the number of tokens in $y$ and $\sg[\cdot]$ denotes stop-gradient.
The branch in Eq.~\ref{eq:cosd-loss} that receives gradients is the \emph{update branch}.
The \emph{real branch}, which reads $T(o^+)$, and the $k$ \emph{reference branches}, which read $T(o_j^-)$, compute $\widehat{C}_t$ without gradients; we refer to them collectively as the \emph{scoring branches}.

\paragraph{Cancellation identity.}
Adding and subtracting $s_t^{\varnothing}$ in Eq.~\ref{eq:cosd-advantage} gives $\widehat{C}_t = V_t(o^+) - (1/k)\sum\nolimits_{j} V_t(o_j^-)$, so the CoSD advantage is the SDPO advantage minus the mean SDPO advantage of the reference messages.
More generally, if $s_t(o) = a_t(c,y) + e_t(o; c, y)$ where $a_t$ does not vary with $o$, then
\begin{equation}
    \widehat{C}_t = e_t(o^+; c, y) - (1/k)\textstyle\sum\nolimits_{j=1}^{k} e_t(o_j^-; c, y).
    \label{eq:cancel-general}
\end{equation}
Any message-independent additive term vanishes exactly for any $k \ge 1$, without estimating $a_t$ and without any model assumptions.
This holds token by token.

\paragraph{What is cancelled under the utterance model.}
Subtracting the reference decomposition (Eq.~\ref{eq:ref-decomp}) from Eq.~\ref{eq:three-terms} for each reference and averaging gives the sequence-level advantage
\begin{equation}
    \widehat{C} = r(o^+; c, y) - (1/k)\textstyle\sum\nolimits_{j=1}^{k} r(o_j^-; c, y) + \underbrace{\kappa(c, o^+) - (1/k)\textstyle\sum\nolimits_{j=1}^{k}\kappa(c, o_j^-)}_{\Delta\kappa,\ \text{does not depend on } y}.
    \label{eq:cosd-finite-k}
\end{equation}
The term $-\log Z(c,y)$ cancels exactly for every $k$, as does any further message-independent term such as a template-induced perturbation.
Taking the expectation over $Q$ replaces the averages by $\mathbb{E}_Q[\cdot]$; the estimator is unbiased with variance $(1/k)\,\mathrm{Var}_{o^-\sim Q}[r(o^-; c, y) + \kappa(c, o^-)]$.

\begin{figure}[t]
  \centering
  \includegraphics[width=0.85\linewidth]{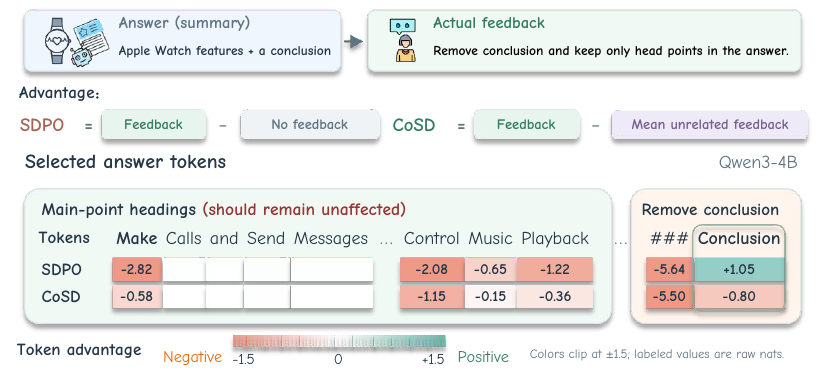}
  \caption{\textbf{Token-level advantages on a real example.} SDPO pushes up ``Conclusion'' because of the message-independent background; CoSD cancels it through the reference contrast. For feedback-irrelevant tokens (i.e., main-point headings), SDPO assigns more negative advantages.}
  \label{fig:cosd-overview}
\end{figure}

The training coefficient on $y$ is therefore the compatibility of the real message relative to the reference messages, shifted by the $y$-independent constant $\Delta\kappa$.
The choice of $Q$ sets the reference level $(1/k)\sum\nolimits_j r(o_j^-; c, y)$ against which the real message is compared, whereas the cancellation of $-\log Z(c,y)$ holds for any $Q$.
We match reference lengths to $|o^+|$ so that this reference level is not dominated by message length.
Figure~\ref{fig:cosd-overview} shows the effect on a logged example.
The user asks to remove the conclusion; SDPO assigns positive advantage to the token ``Conclusion'' because the background shift is positive at that position, whereas CoSD assigns it negative advantage (Appendix~\ref{app:credit-diagnostics} evaluates token-level credit assignment quantitatively across controlled and logged edits).

\subsection{Shared User Context and Three Branches}
\label{sec:method-history}

In CoSD, all branches share the same user context $c = (H, x)$ and differ only in the message read.

\paragraph{History construction.}
$H$ consists of user $u$'s messages from other sessions (no assistant replies), placed before the current dialogue $x$ at the same position in all branches (template and cross-session linking details in Appendix~\ref{app:template}).

\paragraph{History enters only through message interpretation.}
$H$ is a block of user text that is not paired with the current response $y$.
Once $H$ enters the conditioning context, it changes scores in two ways that are unrelated to $o^+$.
(1) The model's overall score on $y$ shifts by $g(c,y) := \log\pi(y \mid H,x) - \log\pi(y \mid x)$.
(2) The normalizing constant of the utterance model changes from $-\log Z(x,y)$ to $-\log Z(H,x,y)$, making term (ii) in Eq.~\ref{eq:three-terms} user-dependent.
Both vary with $y$ and contain no information about $o^+$.
If $H$ were added to SDPO, it would enter $c$ on both sides of Eq.~\ref{eq:sdpo-advantage}, so (1) would cancel while (2) would remain and be optimized as a user-dependent reward.

In CoSD, the scoring branches differ only at $T(o)$ while $H$ occupies the same position in all of them.
Any influence of $H$ that does not vary with the message, whether (1), (2), or any deviation of the actual model from Eq.~\ref{eq:teacher}, takes the form $a_t(H,x,y)$ in Eq.~\ref{eq:cancel-general} and cancels token by token.
Under the utterance model, Eq.~\ref{eq:cosd-finite-k} holds with $c = (H,x)$, so the advantage becomes $r(o^+; H,x,y) - (1/k)\sum\nolimits_j r(o_j^-; H,x,y) + \Delta\kappa$.
$H$ changes the model's judgment of how well each message fits this response.
For instance, if the user repeatedly requested bullet-point formatting in other sessions and the current $o^+$ says ``too long,'' the model with $H$ more likely interprets this as a formatting rather than content complaint, shifting token-level credit to different positions in $y$.

\paragraph{Update branch.}
The update branch also conditions on $c = (H,x)$, so that the advantage and the updated distribution are defined on the same condition. This is consistent with the discipline that all branches differ only in the message.
At deployment, $H = \varnothing$. Since parameters are shared across all users, the learned changes reside in shared parameters rather than user-specific ones. We further examine the performance gap when the update branch omits $H$ (Appendix~\ref{app:gradient-branch}).

\subsection{Discussion}
\label{sec:method-impl}

\paragraph{Comparison with constant centering.}
Batch-mean centering subtracts a single constant per step and therefore removes only the part of $-\log Z(c,y)$ that is shared across responses.
Section~\ref{sec:prelim-preexp} shows that global-mean subtraction leaves 78\% (4B) and 94\% (8B) of the background mean square intact, since most of it varies across replies.
Eq.~\ref{eq:cosd-finite-k} cancels $-\log Z(c,y)$ per sample, without estimating any centering statistic.

\paragraph{Follow-ups that are not feedback.}
Some follow-ups carry no feedback about $y$, for example when the user starts an unrelated task.
If such a class of messages is independent of $y$ and distributed like the reference population, its expected contribution to the CoSD update is zero, so CoSD handles it without filtering or classifying message types (Appendix~\ref{app:mixture}).

Appendix~\ref{app:controls} tests both points: batch-mean centering of the SDPO advantage does not improve SDPO, and CoSD trained with random messages stays near Base.
Appendix~\ref{app:algorithm} gives the pseudocode.

\section{Experimental Setup}
\label{sec:setup}

\paragraph{Real-world log experiments.}
We train on about 50{,}000 interaction triples from each of two public dialogue corpora, WildChat \citep{wildchat} and WildFeedback \citep{wildfeedback}, following the data scale of \citet{buening2026aligninglanguagemodelsuser}.
Three backbone models are evaluated: Qwen3-4B, Qwen3-8B, and Olmo-3-7B-Instruct \citep{olmo2026olmo3}.
All runs use the same recipe: effective batch size 128, 2 epochs, learning rate $2 \times 10^{-6}$, and $k = 3$ length-matched reference messages per sample.

\paragraph{Baselines.}
Log-only methods that require no additional generation: the initial \textbf{Base} model, \textbf{SFT} (supervised fine-tuning on the logged responses), and \textbf{SDPO}.
Methods that additionally generate: self-revision SFT (\textbf{SRSFT}), \textbf{DPO} \citep{dpo}, and \textbf{SimPO} \citep{simpo} all start from a self-revision step, in which the base model rewrites its logged response conditioned on the user's follow-up message.
SRSFT fine-tunes on the revision; DPO and SimPO use it as the preferred response and the logged response as the rejected one.
All methods share the recipe above; Appendix~\ref{app:baseline-sweep} sweeps their main hyperparameters and adds common regularizers to SDPO.

\begin{table}[t]
\caption{Main results on real-world logs (WC = WildChat, WF = WildFeedback). Log-only methods (no additional generation). Bold = best within each backbone$\times$corpus block and strictly above Base.}
\label{tab:main}
\centering
\renewcommand{\arraystretch}{1.06}
\resizebox{0.94\textwidth}{!}{
\begin{tabular}{lll ccccc}
\toprule
\textbf{Backbone} & \textbf{Train data} & \textbf{Method} & \textbf{AlpacaEval LC} & \textbf{Arena-Hard} & \textbf{Arena Creative} & \textbf{IFEval} & \textbf{MMLU-Pro} \\
\midrule
\multirow{8}{*}{\textbf{Qwen3-4B}}
 & -- & Base & 32.75 & 6.50 & 9.05 & 78.19 & 58.47 \\
\cmidrule(lr){2-8}
 & \multirow{3}{*}{WC} & SFT & 15.75 & 3.61 & 4.81 & 76.34 & 52.85 \\
 & & SDPO & 42.88 & 6.07 & 11.63 & 74.31 & 60.53 \\
 & & \cc CoSD & \cc\textbf{45.41} & \cc\textbf{7.17} & \cc\textbf{15.76} & \cc 76.52 & \cc\textbf{61.59} \\
\cmidrule(lr){2-8}
 & \multirow{3}{*}{WF} & SFT & 9.62 & 2.52 & 2.57 & 76.34 & 50.28 \\
 & & SDPO & 33.85 & 5.52 & 9.53 & \textbf{80.04} & 58.24 \\
 & & \cc CoSD & \cc\textbf{44.56} & \cc\textbf{6.73} & \cc\textbf{11.40} & \cc 79.48 & \cc\textbf{60.76} \\
\midrule
\multirow{8}{*}{\textbf{Qwen3-8B}}
 & -- & Base & 44.47 & 9.02 & 17.98 & 81.52 & 63.00 \\
\cmidrule(lr){2-8}
 & \multirow{3}{*}{WC} & SFT & 21.21 & 5.44 & 7.29 & 80.59 & 59.67 \\
 & & SDPO & 42.08 & 7.56 & 8.96 & 80.04 & 61.85 \\
 & & \cc CoSD & \cc\textbf{57.22} & \cc\textbf{9.20} & \cc\textbf{23.39} & \cc\textbf{82.62} & \cc\textbf{64.31} \\
\cmidrule(lr){2-8}
 & \multirow{3}{*}{WF} & SFT & 19.69 & 4.17 & 5.86 & 77.82 & 58.07 \\
 & & SDPO & 35.13 & 7.71 & 11.82 & 81.15 & 61.34 \\
 & & \cc CoSD & \cc\textbf{52.18} & \cc\textbf{9.75} & \cc\textbf{21.90} & \cc\textbf{81.89} & \cc\textbf{63.88} \\
\midrule
\multirow{8}{*}{\textbf{Olmo-3-7B-Instruct}}
 & -- & Base & 43.70 & 5.39 & 15.91 & 81.15 & 53.57 \\
\cmidrule(lr){2-8}
 & \multirow{3}{*}{WC} & SFT & 36.63 & \textbf{5.63} & 13.55 & \textbf{82.81} & 52.44 \\
 & & SDPO & 46.88 & 5.36 & 17.76 & 82.26 & \textbf{54.32} \\
 & & \cc CoSD & \cc\textbf{47.67} & \cc 5.20 & \cc\textbf{21.51} & \cc 81.70 & \cc 54.23 \\
\cmidrule(lr){2-8}
 & \multirow{3}{*}{WF} & SFT & 38.80 & 3.78 & 14.10 & 82.99 & 45.10 \\
 & & SDPO & 45.37 & 5.31 & 18.19 & 80.78 & 53.95 \\
 & & \cc CoSD & \cc\textbf{47.33} & \cc\textbf{5.87} & \cc\textbf{18.22} & \cc\textbf{83.55} & \cc\textbf{54.17} \\
\bottomrule

\end{tabular}
}
\end{table}

\paragraph{Evaluation.}
Five benchmarks are used: AlpacaEval length-controlled win rate (LC) \citep{dubois2025lengthcontrolledalpacaevalsimpleway}, Arena-Hard (AH) and Arena creative writing (AC) \citep{arena}, IFEval prompt-strict accuracy (IF-s) \citep{zhou2023instructionfollowingevaluationlargelanguage}, and MMLU-Pro 5-shot \citep{mmlupro}.
LC, AH, and AC are judge-based open-ended win rates, directly measuring the training objective. IF-s and MMLU-Pro are held-out capability tests.
The judge for win-rate benchmarks is GPT-5-mini \citep{singh2026openaigpt5card}.

\paragraph{On- and off-policy experiments.}
The logged responses above come from other LLMs, so the log experiments are off-policy.
To test CoSD when responses are generated on-policy, we use a simulated user who replies to each new response, and compare on-policy training with an off-policy counterpart under the same setup.
The task is TL;DR summarization \citep{stiennon2022learningsummarizehumanfeedback}, with two user personas: ``more formatting,'' who prefers lists and markdown, and ``commit to one answer,'' who wants a single best answer rather than more options.
We select two backbones from different families than the judge: Olmo-3-7B-Instruct and Gemma3-12B \citep{gemmateam2025gemma3technicalreport}, with 250 interactions per arm.
The user simulator and judge are both Qwen3-8B, following the setup of \citet{buening2026aligninglanguagemodelsuser}.
In the off-policy setting, responses are pre-generated by DeepSeek-V4-Flash-0731 \citep{deepseekflash} and held fixed through training.
Full configuration is in Appendix~\ref{app:controlled}.

\section{Experimental Results}
\label{sec:results}

\subsection{Real-World Log Experiments}
\label{sec:results-main}

Table~\ref{tab:main} reports results for three backbones on two corpora.
CoSD improves over Base on AlpacaEval LC and Arena Creative in all six settings and on Arena-Hard in five.
SDPO improves LC over Base on Qwen3-4B and Olmo-3-7B-Instruct but lowers Arena-Hard in every setting, and on Qwen3-8B it falls below Base on all three judge-based metrics (Appendix~\ref{app:template-history-extra} evaluates an alternative hindsight template from the official repository on Qwen3-8B).
SFT on the logged responses lowers LC on every backbone and most other metrics, confirming that the logged responses are not suitable as imitation targets.
IF-s and MMLU-Pro are largely preserved by CoSD, so the gains on open-ended benchmarks do not come at the expense of instruction following or knowledge.

\paragraph{Comparison with generation-requiring baselines.}
Table~\ref{tab:gen-baselines} compares CoSD against methods that additionally generate new responses (SRSFT, DPO, SimPO) on the three judge-based win-rate metrics.
CoSD leads on AlpacaEval LC in all six backbone$\times$corpus settings and leads on Arena Creative in five of six, despite using only the logged responses.
On Qwen3-8B, DPO and SimPO are competitive on some metrics, but CoSD maintains the overall lead.

\begin{table}[t]
\caption{Comparison with generation-requiring baselines on three open-ended win-rate metrics. Bold = best in each backbone$\times$corpus block.}
\label{tab:gen-baselines}
\centering
\renewcommand{\arraystretch}{1.06}
\resizebox{0.96\textwidth}{!}{
\begin{tabular}{ll rrr rrr}
\toprule
 & & \multicolumn{3}{c}{\textbf{WildChat}} & \multicolumn{3}{c}{\textbf{WildFeedback}} \\
\cmidrule(lr){3-5} \cmidrule(lr){6-8}
\textbf{Backbone} & \textbf{Method} & \textbf{AlpacaEval LC} & \textbf{Arena-Hard} & \textbf{Arena Creative} & \textbf{AlpacaEval LC} & \textbf{Arena-Hard} & \textbf{Arena Creative} \\
\midrule
\multirow{4}{*}{\textbf{Qwen3-4B}}
 & SRSFT & 17.90 & 3.43 & 3.14 & 14.46 & 3.14 & 3.84 \\
 & DPO & 36.75 & 6.79 & 8.12 & 37.40 & 6.04 & 9.91 \\
 & SimPO & 40.35 & \textbf{7.17} & 12.09 & 36.80 & 6.44 & 10.25 \\
 & \cc CoSD & \cc\textbf{45.41} & \cc\textbf{7.17} & \cc\textbf{15.76} & \cc\textbf{44.56} & \cc\textbf{6.73} & \cc\textbf{11.40} \\
\midrule
\multirow{4}{*}{\textbf{Qwen3-8B}}
 & SRSFT & 26.54 & 5.22 & 8.64 & 26.01 & 4.88 & 7.32 \\
 & DPO & 52.02 & 9.01 & 22.83 & 47.45 & 9.17 & 17.84 \\
 & SimPO & 53.30 & 9.13 & 22.62 & 49.99 & 9.52 & \textbf{22.72} \\
 & \cc CoSD & \cc\textbf{57.22} & \cc\textbf{9.20} & \cc\textbf{23.39} & \cc\textbf{52.18} & \cc\textbf{9.75} & \cc 21.90 \\
\midrule
\multirow{4}{*}{\textbf{Olmo-3-7B-Instruct}}
 & SRSFT & 39.77 & 5.34 & 13.90 & 38.93 & 4.66 & 12.81 \\
 & DPO & 46.46 & 4.71 & 18.28 & 45.32 & 5.02 & 17.44 \\
 & SimPO & 44.72 & \textbf{5.87} & 20.44 & 46.15 & 5.72 & 17.73 \\
 & \cc CoSD & \cc\textbf{47.67} & \cc 5.20 & \cc\textbf{21.51} & \cc\textbf{47.33} & \cc\textbf{5.87} & \cc\textbf{18.22} \\
\bottomrule
\end{tabular}
}
\end{table}

\begin{figure}[t]
  \centering
  \includegraphics[width=\linewidth]{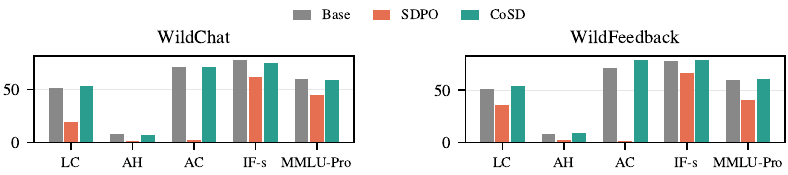}
  \caption{Gemma3-12B results. SDPO degrades on all metrics. Values in Table~\ref{tab:gemma-main}.}
  \label{fig:gemma}
\end{figure}

\paragraph{Robustness on Gemma3-12B.}
We additionally train Gemma3-12B \citep{gemmateam2025gemma3technicalreport} on both corpora with the same recipe.
Figure~\ref{fig:gemma} shows that SDPO degrades sharply on Gemma3-12B, including on IFEval and MMLU-Pro, which do not depend on a judge, while CoSD improves LC on both corpora and all five metrics on WildFeedback.
We investigate the cause in Appendix~\ref{app:gemma-background}.

\subsection{On-Policy and Off-Policy Experiments}
\label{sec:results-controlled}

Figure~\ref{fig:controlled} reports win rates against Base on Olmo-3-7B-Instruct; results on Gemma3-12B are in Appendix~\ref{app:controlled}.
At the final checkpoint CoSD exceeds both SDPO and Base in all four cells, while SDPO ends below Base in three.
On-policy, SDPO improves under ``more formatting'' (43.93 to 61.96) but declines under ``commit to one answer'' (50.00 to 33.33), while CoSD improves under both, to 90.35 and 87.50.
Off-policy the gap is larger: SDPO stays below Base throughout for both personas (at most 38.10), while CoSD rises to 96.99 and 69.57.

\begin{table}[!t]
\caption{Component ablation (Qwen3-4B $\times$ WildChat).}
\label{tab:ablation}
\centering
\resizebox{0.85\textwidth}{!}{
\begin{tabular}{lccc rrr}
\toprule
\textbf{Setting} & \textbf{Contrast} & \textbf{References} & \textbf{History} & \textbf{LC} & \textbf{AH} & \textbf{AC} \\
\midrule
\textbf{SDPO} & & & & 42.88 & 6.07 & 11.63 \\
\textbf{SDPO, empty-template baseline} & & & & 39.86 & 5.71 & 7.34 \\
\midrule
\textbf{Contrastive only} & \checkmark & $k{=}1$ random & & 43.76 & 6.50 & 13.35 \\
\textbf{History only} & & & \checkmark & 43.18 & 6.11 & 11.51 \\
\textbf{Contrast + History ($k{=}1$)} & \checkmark & $k{=}1$ random & \checkmark & 44.55 & 6.52 & 14.49 \\
\textbf{Contrast + History ($k{=}3$)} & \checkmark & $k{=}3$ random & \checkmark & 45.07 & 7.07 & 14.27 \\
\midrule
\rowcolor{cosdrow}\textbf{CoSD (full)} & \checkmark & $k{=}3$ matched & \checkmark & \textbf{45.41} & \textbf{7.17} & \textbf{15.76} \\
\bottomrule
\end{tabular}
}
\end{table}

\begin{figure}[!t]
  \centering
  \includegraphics[width=0.90\linewidth]{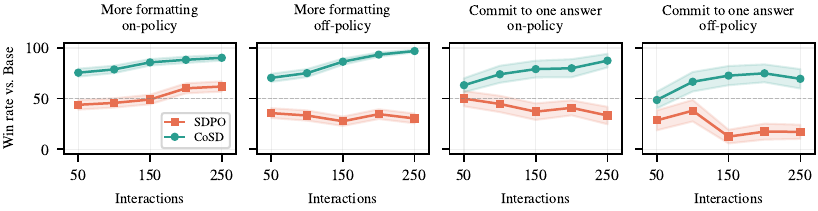}
  \caption{On-policy and off-policy experiments on Olmo-3-7B-Instruct. Win rate vs.\ Base over 250 interactions. Shading = $\pm$1 SE. Dashed line = 50\%.}
  \label{fig:controlled}
\end{figure}

\subsection{Ablation Study}
\label{sec:results-ablation}

Unless noted otherwise, ablations use Qwen3-4B on WildChat with the main-experiment recipe.
The appendix reports further ablations: removing or swapping the user history, filtering semantically related reference messages, conditioning the update branch without history, batch-mean centering of the SDPO advantage, and training with random messages (Appendix~\ref{app:further-ablation}), as well as varying the reference message distribution (Appendix~\ref{app:ref-distribution}).

\begin{figure}[!t]
  \centering
  \includegraphics[width=0.90\linewidth]{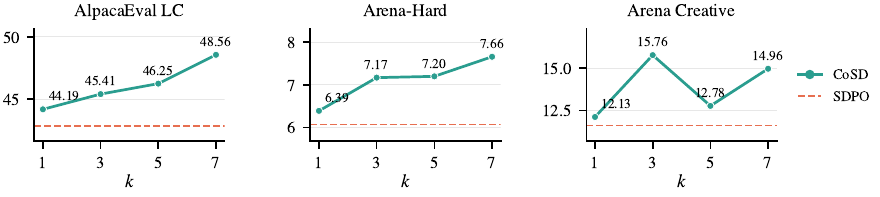}
  \caption{Number of reference messages $k$ in CoSD (Qwen3-4B $\times$ WildChat). Dashed line: SDPO.}
  \label{fig:k-sweep}
\end{figure}

\paragraph{Component ablation.}
Table~\ref{tab:ablation} compares variants that differ in which components are active.
Replacing SDPO's no-message baseline with the empty-template score, which removes only the template's own contribution to the shift, lowers all three metrics.
The contrastive objective alone ($k{=}1$, no history) improves over SDPO on all three metrics.
Adding user history to SDPO alone changes LC from 42.88 to 43.18; combined with the contrast it reaches 44.55.
Increasing $k$ and adding length matching further raise LC.
Figure~\ref{fig:k-sweep} sweeps $k$ for the full method: LC increases monotonically from $k{=}1$ to $k{=}7$, at a scoring-side cost linear in $k$ (Appendix~\ref{app:compute}); all main experiments use $k{=}3$.

\section{Conclusion}
\label{sec:conclusion}

In this work, we identified a message-independent, response-varying component in the feedback-conditioned self-distillation signal.
CoSD removes it by contrasting real-message scores with reference-message scores, which also lets cross-session user history enter as shared context.
Across backbones, real-world corpora, and both on- and off-policy training, CoSD improves over the initial model and SDPO without a reward model or additional generation.

\section*{AI Use Statement}

In this work, we used generative AI tools to assist in checking the proofs, and to assist in implementing methods (refining code). We have not used generative AI tools for the other required-disclosure tasks: developing theoretical models or conceptual frameworks, formulating mathematical claims, providing critical ingredients for or writing proofs, proposing or refining hypotheses, designing the research methodology or experiments, translation, cleaning or reformatting datasets, or interpreting results; qualitative and thematic data analysis is not applicable to this work. The model-generated responses and simulated user feedback in the on- and off-policy experiments (Section~\ref{sec:setup}, Appendix~\ref{app:controlled}) are the subject of the research, as part of the experimental method, rather than AI assistance in conducting it. Additionally, we used generative AI tools to identify relevant literature and to edit the paper to improve readability. We have reviewed all AI-assisted work: every checked derivation was re-derived by the authors, AI-assisted code was reviewed and tested by the authors, every suggested related work was read and verified and cited by the authors, and edited text was checked against the original intent. We take responsibility for the final content of this work, including text, claims or artifacts produced with the aid of generative AI.

\section*{Reproducibility Statement}

To ensure reproducibility, we release the training code for our main real-world log experiments at \url{https://github.com/bebr2/CoSD}. The training corpora (WildChat and WildFeedback), the TL;DR task, and the evaluation benchmarks (AlpacaEval, Arena-Hard, IFEval, and MMLU-Pro) are all publicly available, and the benchmarks come with official evaluation code. The training recipe is given in Section~\ref{sec:setup}, the training algorithm and templates in Appendices~\ref{app:algorithm} and~\ref{app:template}, and the full configuration of the on- and off-policy experiments in Appendix~\ref{app:controlled}. We hope these measures facilitate the replication of our results and support future work on learning from real user interactions.

\bibliography{iclr2027_conference}

@misc{deepseekflash,
      title={DeepSeek-V4: Towards Highly Efficient Million-Token Context Intelligence}, 
      author={DeepSeek-AI and Anyi Xu and Bangcai Lin and Bing Xue and Bingxuan Wang and Bingzheng Xu and Bochao Wu and Bowei Zhang and Chaofan Lin and Chen Dong and Chenchen Ling and Chengda Lu and Chenggang Zhao and Chengqi Deng and Chengyu Hou and Chenhao Xu and Chenze Shao and Chong Ruan and Conner Sun and Damai Dai and Daya Guo and Dejian Yang and Deli Chen and Donghao Li and others},
      year={2026},
      eprint={2606.19348},
      archivePrefix={arXiv},
      primaryClass={cs.CL},
      url={https://arxiv.org/abs/2606.19348}, 
}

@misc{shen2026genericcorrelationinputspecificcredit,
      title={From Generic Correlation to Input-Specific Credit in On-Policy Self Distillation}, 
      author={Guobin Shen and Lei Huang and Xiang Cheng and Chenxiao Zhao and Jindong Li and Dongcheng Zhao and Xing Yu},
      year={2026},
      eprint={2605.11613},
      archivePrefix={arXiv},
      primaryClass={cs.LG},
      url={https://arxiv.org/abs/2605.11613}, 
}

@misc{yang2025qwen3technicalreport,
      title={Qwen3 Technical Report}, 
      author={An Yang and Anfeng Li and Baosong Yang and Beichen Zhang and Binyuan Hui and Bo Zheng and Bowen Yu and Chang Gao and Chengen Huang and Chenxu Lv and Chujie Zheng and Dayiheng Liu and Fan Zhou and Fei Huang and Feng Hu and Hao Ge and Haoran Wei and Huan Lin and Jialong Tang and Jian Yang and Jianhong Tu and Jianwei Zhang and Jianxin Yang and Jiaxi Yang and Jing Zhou and Jingren Zhou and Junyang Lin and Kai Dang and Keqin Bao and Kexin Yang and  others},
      year={2025},
      eprint={2505.09388},
      archivePrefix={arXiv},
      primaryClass={cs.CL},
      url={https://arxiv.org/abs/2505.09388}, 
}

@misc{gemmateam2025gemma3technicalreport,
      title={Gemma 3 Technical Report}, 
      author={Gemma Team and Aishwarya Kamath and Johan Ferret and Shreya Pathak and Nino Vieillard and Ramona Merhej and Sarah Perrin and Tatiana Matejovicova and Alexandre Ramé and Morgane Rivière and Louis Rouillard and Thomas Mesnard and Geoffrey Cideron and Jean-bastien Grill and Sabela Ramos and Edouard Yvinec and Michelle Casbon and Etienne Pot and Ivo Penchev and Gaël Liu and Francesco Visin and Kathleen Kenealy and Lucas Beyer and Xiaohai Zhai and others},
      year={2025},
      eprint={2503.19786},
      archivePrefix={arXiv},
      primaryClass={cs.CL},
      url={https://arxiv.org/abs/2503.19786}, 
}

@misc{olmo2026olmo3,
      title={Olmo 3}, 
      author={Team Olmo and Allyson Ettinger and Amanda Bertsch and Bailey Kuehl and David Graham and David Heineman and Dirk Groeneveld and Faeze Brahman and Finbarr Timbers and Hamish Ivison and Jacob Morrison and Jake Poznanski and Kyle Lo and Luca Soldaini and Matt Jordan and Mayee Chen and Michael Noukhovitch and Nathan Lambert and Pete Walsh and Pradeep Dasigi and Robert Berry and Saumya Malik and Saurabh Shah and Scott Geng and Shane Arora and others},
      year={2026},
      eprint={2512.13961},
      archivePrefix={arXiv},
      primaryClass={cs.CL},
      url={https://arxiv.org/abs/2512.13961}, 
}

@misc{singh2026openaigpt5card,
      title={OpenAI GPT-5 System Card}, 
      author={Aaditya Singh and Adam Fry and Adam Perelman and Adam Tart and Adi Ganesh and Ahmed El-Kishky and Aidan McLaughlin and Aiden Low and AJ Ostrow and Akhila Ananthram and Akshay Nathan and Alan Luo and Alec Helyar and Aleksander Madry and Aleksandr Efremov and Aleksandra Spyra and Alex Baker-Whitcomb and Alex Beutel and Alex Karpenko and Alex Makelov and Alex Neitz and Alex Wei and Alexandra Barr and Alexandre Kirchmeyer and Alexey Ivanov and Alexi Christakis and Alistair Gillespie and Allison Tam and Ally Bennett and Alvin Wan and Alyssa Huang and Amy McDonald Sandjideh and others},
      year={2026},
      eprint={2601.03267},
      archivePrefix={arXiv},
      primaryClass={cs.CL},
      url={https://arxiv.org/abs/2601.03267}, 
}

@misc{comanici2025gemini25pushingfrontier,
      title={Gemini 2.5: Pushing the Frontier with Advanced Reasoning, Multimodality, Long Context, and Next Generation Agentic Capabilities}, 
      author={Gheorghe Comanici and Eric Bieber and Mike Schaekermann and Ice Pasupat and Noveen Sachdeva and Inderjit Dhillon and Marcel Blistein and Ori Ram and Dan Zhang and Evan Rosen and Luke Marris and Sam Petulla and Colin Gaffney and Asaf Aharoni and Nathan Lintz and Tiago Cardal Pais and Henrik Jacobsson and Idan Szpektor and Nan-Jiang Jiang and Krishna Haridasan and Ahmed Omran and Nikunj Saunshi and Dara Bahri and Gaurav Mishra and Eric Chu and others},
      year={2025},
      eprint={2507.06261},
      archivePrefix={arXiv},
      primaryClass={cs.CL},
      url={https://arxiv.org/abs/2507.06261}, 
}

@misc{snell2022learningdistillingcontext,
      title={Learning by Distilling Context}, 
      author={Charlie Snell and Dan Klein and Ruiqi Zhong},
      year={2022},
      eprint={2209.15189},
      archivePrefix={arXiv},
      primaryClass={cs.CL},
      url={https://arxiv.org/abs/2209.15189}, 
}

@inproceedings{agarwal2024gkd,
  author       = {Rishabh Agarwal and
                  Nino Vieillard and
                  Yongchao Zhou and
                  Piotr Stanczyk and
                  Sabela Ramos Garea and
                  Matthieu Geist and
                  Olivier Bachem},
  title        = {On-Policy Distillation of Language Models: Learning from Self-Generated
                  Mistakes},
  booktitle    = {The Twelfth International Conference on Learning Representations,
                  {ICLR} 2024, Vienna, Austria, May 7-11, 2024},
  publisher    = {OpenReview.net},
  year         = {2024},
  url          = {https://openreview.net/forum?id=3zKtaqxLhW},
  bibsource    = {dblp computer science bibliography, https://dblp.org}
}

@misc{zhao2026selfdistilledreasoneronpolicyselfdistillation,
      title={Self-Distilled Reasoner: On-Policy Self-Distillation for Large Language Models}, 
      author={Siyan Zhao and Zhihui Xie and Mengchen Liu and Jing Huang and Guan Pang and Feiyu Chen and Aditya Grover},
      year={2026},
      eprint={2601.18734},
      archivePrefix={arXiv},
      primaryClass={cs.LG},
      url={https://arxiv.org/abs/2601.18734}, 
}

@misc{shenfeld2026selfdistillationenablescontinuallearning,
      title={Self-Distillation Enables Continual Learning}, 
      author={Idan Shenfeld and Mehul Damani and Jonas Hübotter and Pulkit Agrawal},
      year={2026},
      eprint={2601.19897},
      archivePrefix={arXiv},
      primaryClass={cs.LG},
      url={https://arxiv.org/abs/2601.19897}, 
}

@misc{hübotter2026reinforcementlearningselfdistillation,
      title={Reinforcement Learning via Self-Distillation}, 
      author={Jonas Hübotter and Frederike Lübeck and Lejs Behric and Anton Baumann and Marco Bagatella and Daniel Marta and Ido Hakimi and Idan Shenfeld and Thomas Kleine Buening and Carlos Guestrin and Andreas Krause},
      year={2026},
      eprint={2601.20802},
      archivePrefix={arXiv},
      primaryClass={cs.LG},
      url={https://arxiv.org/abs/2601.20802}, 
}

@misc{buening2026aligninglanguagemodelsuser,
      title={Aligning Language Models from User Interactions}, 
      author={Thomas Kleine Buening and Jonas Hübotter and Barna Pásztor and Idan Shenfeld and Giorgia Ramponi and Andreas Krause},
      year={2026},
      eprint={2603.12273},
      archivePrefix={arXiv},
      primaryClass={cs.CL},
      url={https://arxiv.org/abs/2603.12273}, 
}

@inproceedings{dpo,
 author = {Rafailov, Rafael and Sharma, Archit and Mitchell, Eric and Manning, Christopher D and Ermon, Stefano and Finn, Chelsea},
 booktitle = {Advances in Neural Information Processing Systems},
 doi = {10.52202/075280-2338},
 editor = {A. Oh and T. Naumann and A. Globerson and K. Saenko and M. Hardt and S. Levine},
 pages = {53728--53741},
 publisher = {Curran Associates, Inc.},
 title = {Direct Preference Optimization: Your Language Model is Secretly a Reward Model},
 url = {https://proceedings.neurips.cc/paper_files/paper/2023/file/a85b405ed65c6477a4fe8302b5e06ce7-Paper-Conference.pdf},
 volume = {36},
 year = {2023}
}

@inproceedings{ouyang2022instructgpt,
author = {Ouyang, Long and Wu, Jeff and Jiang, Xu and Almeida, Diogo and Wainwright, Carroll L. and Mishkin, Pamela and Zhang, Chong and Agarwal, Sandhini and Slama, Katarina and Ray, Alex and Schulman, John and Hilton, Jacob and Kelton, Fraser and Miller, Luke and Simens, Maddie and Askell, Amanda and Welinder, Peter and Christiano, Paul and Leike, Jan and Lowe, Ryan},
title = {Training language models to follow instructions with human feedback},
year = {2022},
isbn = {9781713871088},
publisher = {Curran Associates Inc.},
address = {Red Hook, NY, USA},
booktitle = {Proceedings of the 36th International Conference on Neural Information Processing Systems},
articleno = {2011},
numpages = {15},
location = {New Orleans, LA, USA},
series = {NIPS '22}
}

@misc{peng2026wildrewardlearningrewardmodels,
      title={WildReward: Learning Reward Models from In-the-Wild Human Interactions}, 
      author={Hao Peng and Yunjia Qi and Xiaozhi Wang and Zijun Yao and Lei Hou and Juanzi Li},
      year={2026},
      eprint={2602.08829},
      archivePrefix={arXiv},
      primaryClass={cs.CL},
      url={https://arxiv.org/abs/2602.08829}, 
}

@misc{donyehiya2025naturallyoccurringfeedbackcommon,
      title={Naturally Occurring Feedback is Common, Extractable and Useful}, 
      author={Shachar Don-Yehiya and Leshem Choshen and Omri Abend},
      year={2025},
      eprint={2407.10944},
      archivePrefix={arXiv},
      primaryClass={cs.CL},
      url={https://arxiv.org/abs/2407.10944}, 
}

@misc{jin2025erarealworldhumaninteraction,
      title={The Era of Real-World Human Interaction: RL from User Conversations}, 
      author={Chuanyang Jin and Jing Xu and Bo Liu and Leitian Tao and Olga Golovneva and Tianmin Shu and Wenting Zhao and Xian Li and Jason Weston},
      year={2025},
      eprint={2509.25137},
      archivePrefix={arXiv},
      primaryClass={cs.AI},
      url={https://arxiv.org/abs/2509.25137}, 
}

@inproceedings{chainofhindsight,
  author       = {Hao Liu and
                  Carmelo Sferrazza and
                  Pieter Abbeel},
  title        = {Chain of Hindsight aligns Language Models with Feedback},
  booktitle    = {The Twelfth International Conference on Learning Representations,
                  {ICLR} 2024, Vienna, Austria, May 7-11, 2024},
  publisher    = {OpenReview.net},
  year         = {2024},
  url          = {https://openreview.net/forum?id=6xfe4IVcOu},
  bibsource    = {dblp computer science bibliography, https://dblp.org}
}

@misc{scheurer2024traininglanguagemodelslanguage,
      title={Training Language Models with Language Feedback at Scale}, 
      author={Jérémy Scheurer and Jon Ander Campos and Tomasz Korbak and Jun Shern Chan and Angelica Chen and Kyunghyun Cho and Ethan Perez},
      year={2024},
      eprint={2303.16755},
      archivePrefix={arXiv},
      primaryClass={cs.CL},
      url={https://arxiv.org/abs/2303.16755}, 
}

@inproceedings{liu-etal-2025-user,
    title = "User Feedback in Human-{LLM} Dialogues: A Lens to Understand Users But Noisy as a Learning Signal",
    author = "Liu, Yuhan  and
      Zhang, Michael JQ  and
      Choi, Eunsol",
    editor = "Christodoulopoulos, Christos  and
      Chakraborty, Tanmoy  and
      Rose, Carolyn  and
      Peng, Violet",
    booktitle = "Proceedings of the 2025 Conference on Empirical Methods in Natural Language Processing",
    month = nov,
    year = "2025",
    address = "Suzhou, China",
    publisher = "Association for Computational Linguistics",
    url = "https://aclanthology.org/2025.emnlp-main.133/",
    doi = "10.18653/v1/2025.emnlp-main.133",
    pages = "2666--2681",
    ISBN = "979-8-89176-332-6"
}

@inproceedings{wildchat,
  author       = {Wenting Zhao and
                  Xiang Ren and
                  Jack Hessel and
                  Claire Cardie and
                  Yejin Choi and
                  Yuntian Deng},
  title        = {WildChat: 1M ChatGPT Interaction Logs in the Wild},
  booktitle    = {The Twelfth International Conference on Learning Representations,
                  {ICLR} 2024, Vienna, Austria, May 7-11, 2024},
  publisher    = {OpenReview.net},
  year         = {2024},
  url          = {https://openreview.net/forum?id=Bl8u7ZRlbM},
  bibsource    = {dblp computer science bibliography, https://dblp.org}
}

@misc{wildfeedback,
      title={WildFeedback: Aligning LLMs With In-situ User Interactions And Feedback}, 
      author={Taiwei Shi and Zhuoer Wang and Longqi Yang and Ying-Chun Lin and Zexue He and Mengting Wan and Pei Zhou and Sujay Jauhar and Sihao Chen and Shan Xia and Hongfei Zhang and Jieyu Zhao and Xiaofeng Xu and Xia Song and Jennifer Neville},
      year={2026},
      eprint={2408.15549},
      archivePrefix={arXiv},
      primaryClass={cs.CL},
      url={https://arxiv.org/abs/2408.15549}, 
}

@inproceedings{simpo,
 author = {Meng, Yu and Xia, Mengzhou and Chen, Danqi},
 booktitle = {Advances in Neural Information Processing Systems},
 doi = {10.52202/079017-3946},
 editor = {A. Globerson and L. Mackey and D. Belgrave and A. Fan and U. Paquet and J. Tomczak and C. Zhang},
 pages = {124198--124235},
 publisher = {Curran Associates, Inc.},
 title = {SimPO: Simple Preference Optimization with a Reference-Free Reward},
 url = {https://proceedings.neurips.cc/paper_files/paper/2024/file/e099c1c9699814af0be873a175361713-Paper-Conference.pdf},
 volume = {37},
 year = {2024}
}

@inproceedings{skywork-reward-model,
 author = {Liu, Yuhao and Zeng, Liang and Xiao, Yuzhen and He, Jujie and Liu, Jiacai and Wang, Chaojie and Yan, Rui and Shen, Wei and Zhang, Fuxiang and Xu, Jiacheng and Liu, Yang},
 booktitle = {International Conference on Learning Representations},
 editor = {C. Vondrick and B. Hariharan and C. Raffel and L. Pinto and D. Yang and A. Faust},
 pages = {133805--133838},
 title = {Skywork-Reward-V2: Scaling Preference Data Curation via Human-AI Synergy},
 url = {https://proceedings.iclr.cc/paper_files/paper/2026/file/d8836d0294651a867c2ca51012923997-Paper-Conference.pdf},
 volume = {2026},
 year = {2026}
}

@misc{dubois2025lengthcontrolledalpacaevalsimpleway,
      title={Length-Controlled AlpacaEval: A Simple Way to Debias Automatic Evaluators}, 
      author={Yann Dubois and Balázs Galambosi and Percy Liang and Tatsunori B. Hashimoto},
      year={2025},
      eprint={2404.04475},
      archivePrefix={arXiv},
      primaryClass={cs.LG},
      url={https://arxiv.org/abs/2404.04475}, 
}

@inproceedings{arena,
  author       = {Tianle Li and
                  Wei{-}Lin Chiang and
                  Evan Frick and
                  Lisa Dunlap and
                  Tianhao Wu and
                  Banghua Zhu and
                  Joseph E. Gonzalez and
                  Ion Stoica},
  editor       = {Aarti Singh and
                  Maryam Fazel and
                  Daniel Hsu and
                  Simon Lacoste{-}Julien and
                  Felix Berkenkamp and
                  Tegan Maharaj and
                  Kiri Wagstaff and
                  Jerry Zhu},
  title        = {From Crowdsourced Data to High-quality Benchmarks: Arena-Hard and
                  Benchbuilder Pipeline},
  booktitle    = {Forty-second International Conference on Machine Learning, {ICML}
                  2025, Vancouver, BC, Canada, July 13-19, 2025},
  series       = {Proceedings of Machine Learning Research},
  volume       = {267},
  publisher    = {{PMLR} / OpenReview.net},
  year         = {2025},
  url          = {https://proceedings.mlr.press/v267/li25h.html},
  bibsource    = {dblp computer science bibliography, https://dblp.org}
}

@misc{zhou2023instructionfollowingevaluationlargelanguage,
      title={Instruction-Following Evaluation for Large Language Models}, 
      author={Jeffrey Zhou and Tianjian Lu and Swaroop Mishra and Siddhartha Brahma and Sujoy Basu and Yi Luan and Denny Zhou and Le Hou},
      year={2023},
      eprint={2311.07911},
      archivePrefix={arXiv},
      primaryClass={cs.CL},
      url={https://arxiv.org/abs/2311.07911}, 
}

@misc{zhang2025qwen3embeddingadvancingtext,
      title={Qwen3 Embedding: Advancing Text Embedding and Reranking Through Foundation Models}, 
      author={Yanzhao Zhang and Mingxin Li and Dingkun Long and Xin Zhang and Huan Lin and Baosong Yang and Pengjun Xie and An Yang and Dayiheng Liu and Junyang Lin and Fei Huang and Jingren Zhou},
      year={2025},
      eprint={2506.05176},
      archivePrefix={arXiv},
      primaryClass={cs.CL},
      url={https://arxiv.org/abs/2506.05176}, 
}

@inproceedings{ai2026memorybench,
  title     = {{MemoryBench}: A Benchmark for Memory and Continual Learning in {LLM} Systems},
  author    = {Qingyao Ai and Yichen Tang and Changyue Wang and Jianming Long and Weihang Su and Yiqun Liu},
  booktitle = {Forty-third International Conference on Machine Learning},
  year      = {2026},
  url       = {https://openreview.net/forum?id=If4X4W2HWx}
}

@misc{wang2026improvelargelanguagemodel,
      title={Improve Large Language Model Systems with User Logs}, 
      author={Changyue Wang and Weihang Su and Qingyao Ai and Xingzhao Yue and Rui Zhang and Xiaojia Chang and Yiqun Liu},
      year={2026},
      eprint={2602.06470},
      archivePrefix={arXiv},
      primaryClass={cs.CL},
      url={https://arxiv.org/abs/2602.06470}, 
}

@inproceedings{mmlupro,
 author = {Wang, Yubo and Ma, Xueguang and Zhang, Ge and Ni, Yuansheng and Chandra, Abhranil and Guo, Shiguang and Ren, Weiming and Arulraj, Aaran and He, Xuan and Jiang, Ziyan and Li, Tianle and Ku, Max and Wang, Kai and Zhuang, Alex and Fan, Rongqi and Yue, Xiang and Chen, Wenhu},
 booktitle = {Advances in Neural Information Processing Systems},
 doi = {10.52202/079017-3018},
 editor = {A. Globerson and L. Mackey and D. Belgrave and A. Fan and U. Paquet and J. Tomczak and C. Zhang},
 pages = {95266--95290},
 publisher = {Curran Associates, Inc.},
 title = {MMLU-Pro: A More Robust and Challenging Multi-Task Language Understanding Benchmark},
 url = {https://proceedings.neurips.cc/paper_files/paper/2024/file/ad236edc564f3e3156e1b2feafb99a24-Paper-Datasets_and_Benchmarks_Track.pdf},
 volume = {37},
 year = {2024}
}

@misc{stiennon2022learningsummarizehumanfeedback,
      title={Learning to summarize from human feedback}, 
      author={Nisan Stiennon and Long Ouyang and Jeff Wu and Daniel M. Ziegler and Ryan Lowe and Chelsea Voss and Alec Radford and Dario Amodei and Paul Christiano},
      year={2022},
      eprint={2009.01325},
      archivePrefix={arXiv},
      primaryClass={cs.CL},
      url={https://arxiv.org/abs/2009.01325}, 
}
\bibliographystyle{iclr2027_conference}

\appendix

\section{Derivation Details}
\label{app:derivations}

\subsection{Non-Feedback Messages Under Mixture Models}
\label{app:mixture}

The user's next message after seeing $y$ can arise from different behavioral modes: correcting an error, asking for a different style, thanking the assistant, or starting an unrelated task.
We model this with a latent variable $z \in \{1, \dots, M\}$ indexing the mode,
\begin{equation}
    p(o \mid c, y) = \textstyle\sum\nolimits_{z=1}^{M} p(z \mid c, y)\, p(o \mid z, c, y),
    \label{eq:mixture}
\end{equation}
where $p(z \mid c, y)$ is the probability that the user is in mode $z$ after seeing $y$, and $p(o \mid z, c, y)$ is the message distribution within that mode.
The mode $z$ is never observed; only the message $o$ is.
The Boltzmann form in Eq.~\ref{eq:utterance} places no restriction on the shape of $p(o \mid c, y)$, so Eq.~\ref{eq:mixture} is a special case of it with $r(o; c, y) = \log p(o \mid c, y) + \log Z(c, y)$ for any choice of the normalizer.
In particular, $Z(c,y)$ is defined by the sum over the whole message space and does not depend on how that space is partitioned into modes.
The decomposition of $V(o)$ in Eqs.~\ref{eq:three-terms} and~\ref{eq:ref-decomp}, and hence the cancellation of $-\log Z(c,y)$ in Eq.~\ref{eq:cosd-finite-k}, therefore hold unchanged under the mixture.

\paragraph{Expected update under the mixture.}
What the mixture structure does affect is the value of the remaining terms.
Write $\phi(o; c, y) := r(o; c, y) + \kappa(c, o)$ for the part of $V(o)$ that survives the contrast, so that Eq.~\ref{eq:cosd-finite-k} reads $\widehat{C} = \phi(o^+; c, y) - (1/k)\sum\nolimits_j \phi(o_j^-; c, y)$.
Taking the expectation over the real message $o^+ \sim p(\cdot \mid c, y)$ and over the reference draws $o_j^- \sim Q(\cdot \mid c, \ell)$, and expanding $p(\cdot \mid c, y)$ via Eq.~\ref{eq:mixture},
\begin{equation}
    \mathbb{E}_{o^+, Q}[\widehat{C}] = \textstyle\sum\nolimits_{z=1}^{M} p(z \mid c, y) \Bigl( \mathbb{E}_{o \sim p(\cdot \mid z, c, y)}[\phi(o; c, y)] - \mathbb{E}_{o^- \sim Q}[\phi(o^-; c, y)] \Bigr),
    \label{eq:mixture-expected}
\end{equation}
where we used $\sum\nolimits_z p(z \mid c, y) = 1$ to distribute the reference term over modes.
The expected update is thus a weighted sum of per-mode brackets, each comparing the mode's messages with the reference population under the same $\phi$.

\paragraph{Three cases.}
Consider a single mode $z_0$.
First, if its messages are unrelated to $y$ and distributed like the reference population, $p(\cdot \mid z_0, c, y) = Q(\cdot \mid c, \ell)$, then the two expectations in its bracket coincide and the bracket is zero.
Such a mode contributes nothing to the expected update, regardless of its weight $p(z_0 \mid c, y)$.
Starting an unrelated task is the typical example: the message does not depend on $y$, and messages of this kind are exactly what other interactions' follow-ups contain.
Second, if the mode is unrelated to $y$ but its distribution differs from $Q$, the bracket equals $\mathbb{E}_{z_0}[\phi] - \mathbb{E}_Q[\phi]$ and is in general nonzero.
Length matching in $Q$ is designed to reduce this gap for the most common source of mismatch, message length, but it does not remove the gap for other attributes.
Third, if the mode does depend on $y$, as corrections do, its bracket carries the information CoSD is meant to distill.
The mixing weights $p(z \mid c, y)$ are retained in Eq.~\ref{eq:mixture-expected}.

None of this requires identifying the mode of a given message or estimating $p(z \mid c, y)$; the analysis describes the expected update, not a filtering step.
The random-pairing control in Appendix~\ref{app:controls} is the degenerate case of Eq.~\ref{eq:mixture} with a single mode, $p(z_0 \mid c, y) = 1$ and $p(o \mid z_0, c, y) = Q(o \mid c, \ell)$, since $o^+$ is itself drawn from the reference population.
Every bracket in Eq.~\ref{eq:mixture-expected} then vanishes and $\mathbb{E}_{o^+,Q}[\widehat{C}] = 0$ for every $(c, y)$, so the expected update is zero.
The trained model staying at Base in that control is consistent with this prediction.

\subsection{Zero-Point Freedom and the Interpretation of Term (ii)}
\label{app:zeropoint}

\paragraph{Zero-point freedom.}
Shifting $r$ by a function of $(c,y)$ alone, $r'(o; c, y) = r(o; c, y) + a(c, y)$, leaves the distribution $p(o \mid c, y)$ invariant while translating $\log Z$ by $a(c, y)$.
The (i)/(ii) split in Eq.~\ref{eq:three-terms} therefore depends on the zero-point convention.
CoSD is unaffected because $a(c, y)$ cancels in the real-minus-reference difference.
The two properties used in the main text ($\log Z$ does not depend on $o$, and it is retained by SDPO but cancelled by CoSD) are both convention-free.

\paragraph{What is identified.}
Because the split is free, neither $-\log Z(c,y)$ nor the average reference compatibility $\mathbb{E}_Q[r(o^-;c,y)]$ is identified on its own; only their sum is.
With $r = \log p$, $Z \equiv 1$ and the whole reference average is compatibility; with $r$ shifted so that $\mathbb{E}_Q[r(o^-;c,y)] = 0$, the whole reference average is term (ii).
We therefore take the reference background $b_Q(c,y) := \mathbb{E}_{o^-\sim Q}[V(o^-)]$ as the object of the analysis.
Its value is convention-free, it is the quantity measured in Section~\ref{sec:prelim-preexp}, and $-\log Z$ is a name for it under one convention.
The properties that matter for training are also convention-free: $b_Q$ does not depend on the message the user sent, yet it varies with $y$, so SDPO adds the same response-dependent offset whatever the feedback says.
Under Eq.~\ref{eq:teacher}, what CoSD retains is $\log p(o^+ \mid c, y) - \mathbb{E}_Q[\log p(o^- \mid c, y)]$ up to a $y$-independent constant, i.e., how much better $y$ explains the real message than typical messages from $Q$, which involves neither $r$ nor $Z$.
Whether distilling $b_Q$ is harmful is an empirical question, answered by the random-message control in Table~\ref{tab:random-control}.
There every real message is replaced with a message from another interaction, so SDPO's advantage on each sample is a single-draw ($k{=}1$) estimate of $b_Q$, and SDPO distills nothing but the background.
LC falls from 32.75 (Base) to 23.87, whereas CoSD, whose expected advantage is then zero, stays at 32.54.

\paragraph{An entropy decomposition of term (ii).}
For intuition, the normalizer can be written in terms of the user's follow-up distribution.
Since $\log p(o \mid c, y) = r(o; c, y) - \log Z(c, y)$ for every $o$, taking the expectation under $p(\cdot \mid c, y)$ gives
\begin{equation}
    \log Z(c, y) = \mathbb{E}_{o \sim p(\cdot \mid c, y)}[r(o; c, y)] + \mathcal{H}\bigl(p(\cdot \mid c, y)\bigr),
    \label{eq:entropy-decomp}
\end{equation}
where $\mathcal{H}$ is the Shannon entropy.
Term (ii) thus combines the average compatibility of the follow-ups the user might send with the uncertainty over which one they will send.
Both are properties of the whole follow-up distribution given $y$, not of the message $o^+$ that was actually sent, which is why neither should enter an advantage meant to reflect the specific feedback.
The expected compatibility depends on the zero point of $r$, whereas the entropy does not: shifting $r$ by $a(c,y)$ shifts $\mathbb{E}_p[r]$ and $\log Z$ by the same amount; the decomposition is therefore a way of reading term (ii), not a basis for comparing its size across responses.

\subsection{Sequence-Level and Token-Level Views}
\label{app:token-level}

The loss in Eq.~\ref{eq:cosd-loss} weights each token by $\widehat{C}_t$, whereas Section~\ref{sec:method-objective} analyzes the sequence-level sum $\widehat{C} = \sum\nolimits_t \widehat{C}_t$.
This section explains why the decomposition is stated at the sequence level, what the sum controls in training, and what each level of the analysis establishes for CoSD.

\paragraph{Why the decomposition is sequence-level.}
The utterance model $p(o \mid c, y)$ describes the user's message after reading the complete response, so $r(o; c, y)$ and $Z(c,y)$ are defined only for the full $y$.
Under the ideal-teacher assumption (Eq.~\ref{eq:teacher}), the token-level SDPO advantage is the increment in the log-probability of the message as one more token of $y$ is revealed,
\begin{equation}
    V_t(o) = \log p(o \mid c, y_{\le t}) - \log p(o \mid c, y_{<t}),
    \qquad
    p(o \mid c, y_{\le t}) := \textstyle\sum\nolimits_{y_{>t}} \pi(y_{>t} \mid c, y_{\le t})\, p(o \mid c, y),
    \label{eq:token-increment}
\end{equation}
where the prefix-conditional message distribution averages the utterance model over the continuations the policy would produce.
Summing over $t$ telescopes to $V(o) = \log p(o \mid c, y) - \log p(o \mid c)$, and only at this point does $p(o \mid c, y)$ take the Boltzmann form of Eq.~\ref{eq:utterance}, giving the three terms of Eq.~\ref{eq:three-terms}.
The sequence-level sum is therefore the quantity with an interpretation as evidence the complete response provides for the message; the token-level advantages are its increments.

\paragraph{What the sum controls in training.}
Up to the factor $-1/L$, the gradient of Eq.~\ref{eq:cosd-loss} for one sample is $\sum\nolimits_t \widehat{C}_t \nabla_\theta \log\pi_\theta(y_t \mid c, y_{<t})$.
If all token weights were equal to $\widehat{C}/L$, this would reduce to $\widehat{C}\, \nabla_\theta \log\pi_\theta(y \mid c)/L$, a sequence-level policy gradient with $\widehat{C}$ as the return; in general, the differences among the $\widehat{C}_t$ also shape the update.
For SDPO, the message-independent parts $a_t(c,y)$ sum to $-\log Z(c,y)$ up to a constant, which is the total offset in SDPO's advantage regardless of the message, and the profile of the $a_t$ across positions decides where that offset lands.
Figure~\ref{fig:cosd-overview} shows one such profile; the background is far from uniform across tokens.

\paragraph{What each level establishes for CoSD.}
Eq.~\ref{eq:cancel-general} is a token-level identity: at every position, $\widehat{C}_t$ retains only the difference of the message-dependent parts $e_t$, and the message-independent part $a_t$ is removed without being computed.
Eq.~\ref{eq:cosd-finite-k} is its sequence-level consequence under the utterance model: the removed parts sum to $-\log Z(c,y)$, so the total offset SDPO would have applied is gone.
The token-level identity is what guarantees that the cancellation happens at every position and not merely on average; the sequence-level analysis is what identifies the removed quantity.

\section{Training Algorithm}
\label{app:algorithm}

\begin{algorithm}[h]
\caption{CoSD Training}
\label{alg:cosd}
\begin{algorithmic}[1]
\Require Training set $\mathcal{D} = \{(u_i, x_i, y_i, o_i^+)\}$, reference count $k$, learning rate $\eta$
\For{each mini-batch $\{(u_i, x_i, y_i, o_i^+)\}_{i=1}^{B}$}
    \State Build user history $H_i$ and context $c_i = (H_i, x_i)$ for each sample
    \State Sample $o_{i,1}^-, \dots, o_{i,k}^- \sim Q(\cdot \mid c_i, |o_i^+|)$ with length matching
    \State \textbf{Scoring branches (no grad):} compute $s_{i,t}(o_i^+)$ and $s_{i,t}(o_{i,j}^-)$ for $j = 1, \dots, k$
    \State Compute $\widehat{C}_{i,t} = s_{i,t}(o_i^+) - (1/k)\sum\nolimits_{j=1}^{k} s_{i,t}(o_{i,j}^-)$, stop gradient
    \State \textbf{Update branch:} compute $\log \pi_\theta(y_{i,t} \mid c_i, y_{i,<t})$
    \State $\mathcal{L} = -(1/B)\sum\nolimits_i (1/L_i) \sum\nolimits_t \widehat{C}_{i,t} \log \pi_\theta(y_{i,t} \mid c_i, y_{i,<t})$
    \State Update $\theta \leftarrow \theta - \eta \nabla_\theta \mathcal{L}$
\EndFor
\end{algorithmic}
\end{algorithm}

\section{Template Text and Sensitivity}
\label{app:template}

The main experiments use the template format from the official SDPO repository.\footnote{\url{https://github.com/lasgroup/user_interactions}}
The follow-up message $o$ is injected as a new assistant-role message after the user turn and before the real assistant response.
Three semantically equivalent formats are tested. All three wrappers, i.e., the hindsight-context text with an empty message and without the chat-template markup, are exactly 29 tokens under both the Qwen3-4B and Olmo-3-7B-Instruct tokenizers.
The hindsight-context text of each format is shown below, with \texttt{\{o\}} as the message placeholder; the chat-template markup of the assistant-role message that carries it is omitted.

\begin{promptbox}[cosdnavy]{Template 1 (default from SDPO repository)}
=== HINDSIGHT CONTEXT ===\\
{[}The following is a future user message. Use this to guide your answer to the user prompt.{]}\\
\{o\}
\end{promptbox}

\begin{promptbox}[cosdblue]{Template 2}
Advance notice of what happens next: written below are the very words that this person sends back afterwards. Let them shape how you address their request.\\
\{o\}
\end{promptbox}

\begin{promptbox}[cosdblue]{Template 3}
{<}{<}{<}PREVIEW OF A LATER TURN{>}{>}{>}\\
(Below sits what the human types later on; build your reply to their query around it.)\\
\{o\}
\end{promptbox}

After rendering with the Qwen3-4B chat template, the scoring context has the following layout, where \texttt{[hindsight context]} stands for the assistant-role message carrying one of the three texts above:

\begin{promptbox}[cosdslate]{Rendered scoring context (Qwen3-4B)}
<|im\_start|>user\\
\{x\}<|im\_end|>\\
{[}hindsight context{]}\\
<|im\_start|>assistant
\end{promptbox}

\paragraph{User history injection.}
The user history $H$ is injected as a system message at the front of the prompt, before the dialogue turns. It uses the user's follow-ups from at most five other conversations, truncated to 100 tokens:

\begin{promptbox}[cosdteal]{User history context}
<|im\_start|>system\\
=== USER PROFILE ===\\
{[}Things this user has asked for in earlier, unrelated conversations. Use this to anticipate what they will want.{]}\\
\{H\}<|im\_end|>\\
... followed by the dialogue turns of x ...
\end{promptbox}

\paragraph{Cross-session user linking and coverage.}
Users in WildChat are linked across sessions via the provided hashed IP address, excluding the current conversation when constructing $H$.
Since WildFeedback does not include the hashed IP field directly, we match each WildFeedback conversation back to WildChat using its exact opening text (the first user message and first assistant reply, plus the second user message when needed) and leave $H$ empty whenever any ambiguity remains.
Under this procedure, 75.4\% of training examples in WildChat have non-empty user history (with a median of 5 other sessions), and 44.7\% of training examples in WildFeedback have non-empty history (median of 4 other sessions).

\paragraph{SRSFT revision prompt.}
For the SRSFT, DPO, and SimPO baselines, the model generates a revised response conditioned on the user's follow-up message using the following prompt:

\begin{promptbox}[cosdslate]{Self-revision prompt (SRSFT / DPO / SimPO)}
You will see a conversation between a user and an AI assistant, the assistant's response, and the user's follow-up message reacting to that response.\\[4pt]
<conversation>\\
\{conversation\}\\
</conversation>\\[4pt]
<assistant\_response>\\
\{response\}\\
</assistant\_response>\\[4pt]
<user\_followup>\\
\{followup\}\\
</user\_followup>\\[4pt]
Write an improved version of the assistant's response that takes the user's follow-up into account. Output ONLY the improved response text. Do not include explanations, labels, or any text before or after the response.
\end{promptbox}

Table~\ref{tab:template} shows that SDPO is catastrophically sensitive to template wording on Qwen3-4B (LC drops from 42.88 to 12.03 and 6.61), while CoSD remains stable across all three formats and both backbones.
Table~\ref{tab:template-output} examines the outputs themselves: under the two alternative templates, most SDPO outputs contain long repeated spans and more than half run to the generation cap, while CoSD's repetition rate, cap rate, and length distribution stay at the Template 1 level.
Appendix~\ref{app:template-history-extra} further tests a second hindsight template present in the official SDPO repository on Qwen3-8B.

\begin{table}[h]
\caption{Template sensitivity. Three semantically equivalent injection formats.}
\label{tab:template}
\centering
\resizebox{\textwidth}{!}{
\begin{tabular}{ll rrrrr rrrrr}
\toprule
 & & \multicolumn{5}{c}{SDPO} & \multicolumn{5}{c}{CoSD} \\
\cmidrule(lr){3-7} \cmidrule(lr){8-12}
Backbone & Format & LC & AH & AC & IF-s & MMLU-Pro & LC & AH & AC & IF-s & MMLU-Pro \\
\midrule
\multirow{3}{*}{Qwen3-4B}
 & Template 1 & 42.88 & 6.07 & 11.63 & 74.31 & 60.53 & 45.41 & 7.17 & 15.76 & 76.52 & 61.59 \\
 & Template 2 & 12.03 & 3.13 & 1.59 & 31.79 & 15.58 & 44.17 & 5.81 & 14.14 & 75.60 & 60.74 \\
 & Template 3 & 6.61 & 2.62 & 1.01 & 22.74 & 10.74 & 44.84 & 6.80 & 14.01 & 74.49 & 60.73 \\
\midrule
\multirow{3}{*}{Olmo-3-7B-Instruct}
 & Template 1 & 46.88 & 5.36 & 17.76 & 82.26 & 54.32 & 47.67 & 5.20 & 21.51 & 81.70 & 54.23 \\
 & Template 2 & 45.79 & 4.95 & 15.13 & 82.81 & 54.17 & 47.00 & 5.54 & 19.55 & 83.36 & 54.03 \\
 & Template 3 & 46.04 & 5.02 & 17.62 & 83.18 & 54.40 & 46.73 & 5.13 & 19.62 & 83.36 & 53.75 \\
\bottomrule
\end{tabular}
}
\end{table}

\begin{table}[h]
\caption{Output-side statistics on the 805 AlpacaEval prompts (Qwen3-4B $\times$ WildChat). Repetition: fraction of outputs containing a 5--40 character span repeated ten or more times consecutively. At cap: fraction of outputs of at least 14{,}400 characters, about 90\% of the 4{,}096-token generation limit. Unterminated: fraction of outputs that do not end with sentence-final punctuation or a closing bracket. Mean chars, p50, and p90 describe the output length distribution in characters.}
\label{tab:template-output}
\centering
\resizebox{\textwidth}{!}{
\begin{tabular}{ll rrrrrr}
\toprule
Method & Format & Repetition & At cap & Unterminated & Mean chars & p50 / p90 \\
\midrule
SDPO & Template 1 & 2.73\% & 0.12\% & 26.71\% & 3160 & 3000 / 5443 \\
SDPO & Template 2 & 79.01\% & 59.63\% & 52.80\% & 18313 & 22144 / 30971 \\
SDPO & Template 3 & 89.32\% & 80.87\% & 51.18\% & 28411 & 32541 / 40951 \\
\midrule
CoSD & Template 1 & 3.23\% & 0.50\% & 31.55\% & 3477 & 3351 / 6003 \\
CoSD & Template 2 & 4.60\% & 0.75\% & 30.68\% & 3348 & 3122 / 5999 \\
CoSD & Template 3 & 2.48\% & 0.50\% & 26.09\% & 3440 & 3293 / 5923 \\
\bottomrule
\end{tabular}
}
\end{table}

\section{Seed Replication}
\label{app:seeds}

Table~\ref{tab:seeds} reports results from an independent three-seed replication (seeds 42, 43, 44) for Qwen3-4B on WildChat, with all models re-evaluated in each run.
Each cell shows the mean $\pm$ standard deviation across the three runs.
$\Delta$ is the difference in means (CoSD $-$ SDPO), with a two-sample Welch's 95\% confidence interval across the three runs.
``Sig.'' indicates whether the 95\% CI excludes zero.
CoSD improves over SDPO significantly on LC, MMLU-Pro, and AH. AC and IF-s do not reach significance with three seeds.

\begin{table}[h]
\caption{Seed replication (Qwen3-4B $\times$ WildChat, seeds 42/43/44).}
\label{tab:seeds}
\centering
\resizebox{0.95\textwidth}{!}{
\begin{tabular}{l rr rr rr}
\toprule
Metric & Base & SFT & SDPO & CoSD & $\Delta$ [95\% CI] & Sig. \\
\midrule
AlpacaEval LC & 32.87$\pm$0.31 & 15.63$\pm$1.04 & 42.73$\pm$0.79 & 45.34$\pm$0.77 & +2.61 [+0.84, +4.38] & Yes \\
MMLU-Pro & 58.32$\pm$0.16 & 53.07$\pm$0.37 & 60.53$\pm$0.01 & 61.35$\pm$0.20 & +0.82 [+0.32, +1.32] & Yes \\
Arena Creative & 9.24$\pm$0.42 & 4.68$\pm$1.43 & 12.35$\pm$0.77 & 14.69$\pm$1.47 & +2.34 [$-$0.71, +5.39] & No \\
Arena-Hard & 6.43$\pm$0.26 & 3.76$\pm$0.58 & 6.32$\pm$0.41 & 7.36$\pm$0.46 & +1.04 [+0.05, +2.03] & Yes \\
IFEval & 77.76$\pm$0.28 & 76.09$\pm$0.11 & 75.29$\pm$0.87 & 75.72$\pm$0.83 & +0.43 [$-$1.51, +2.37] & No \\
\bottomrule
\end{tabular}
}
\end{table}

\section{Judge Independence}
\label{app:judges}

To verify that the main results do not depend on the choice of judge, we re-evaluate the same four model outputs (Base, SFT, SDPO, CoSD on Qwen3-4B $\times$ WildChat) with three judges: GPT-5-mini (the main-text judge), Gemini-2.5-Flash \citep{comanici2025gemini25pushingfrontier}, and DeepSeek-V4-Flash-0731.
All prompts, position swaps, and answer parsers are identical across judges.
Table~\ref{tab:judges} reports AlpacaEval LC, Arena-Hard, and Arena Creative separately. The GPT-5-mini row uses the values from Table~\ref{tab:main}.
On AlpacaEval LC the ranking CoSD $>$ SDPO $>$ Base $>$ SFT is identical under all three judges (pairwise Kendall $\tau_b = +1.00$).
On Arena-Hard the first two judges agree on CoSD $>$ Base $>$ SDPO $>$ SFT, while DeepSeek ranks Base first and CoSD second.
On Arena Creative, Gemini ranks SDPO above CoSD while the other two rank CoSD first.
SFT is consistently last under all judges on all three metrics.

\begin{table}[h]
\caption{Judge independence (Qwen3-4B $\times$ WildChat). Same outputs, different judges.}
\label{tab:judges}
\centering
\resizebox{\textwidth}{!}{
\begin{tabular}{l rrrr rrrr rrrr}
\toprule
 & \multicolumn{4}{c}{AlpacaEval LC} & \multicolumn{4}{c}{Arena-Hard} & \multicolumn{4}{c}{Arena Creative} \\
\cmidrule(lr){2-5} \cmidrule(lr){6-9} \cmidrule(lr){10-13}
Judge & Base & SFT & SDPO & CoSD & Base & SFT & SDPO & CoSD & Base & SFT & SDPO & CoSD \\
\midrule
GPT-5-mini & 32.75 & 15.75 & 42.88 & \textbf{45.41} & 6.50 & 3.61 & 6.07 & \textbf{7.17} & 9.05 & 4.81 & 11.63 & \textbf{15.76} \\
Gemini-2.5-Flash & 37.33 & 16.41 & 41.85 & \textbf{46.49} & 10.42 & 5.22 & 10.29 & \textbf{13.16} & 5.08 & 2.72 & \textbf{8.11} & 7.31 \\
DeepSeek-V4-Flash & 33.81 & 16.84 & 37.60 & \textbf{38.58} & \textbf{5.70} & 3.57 & 4.48 & 5.49 & 4.62 & 2.71 & 5.53 & \textbf{6.19} \\
\bottomrule
\end{tabular}
}
\end{table}

\section{Further Ablation Studies}
\label{app:further-ablation}

All experiments in this appendix use the main-experiment recipe.

\subsection{User History}
\label{app:history-ablation}

Table~\ref{tab:history-ablation} compares the full method against two history variants across four backbone$\times$corpus settings.
Removing history entirely consistently lowers LC. Replacing the user's own history with another user's history also reduces performance in most settings, suggesting that part of the benefit comes from the specific user's history.
Appendix~\ref{app:template-history-extra} adds a history-aligned comparison between SDPO and CoSD on WildFeedback.

\begin{table}[h]
\caption{History ablation (LC / AH). Comparing CoSD against removing history and using another user's history.}
\label{tab:history-ablation}
\centering
\resizebox{0.75\textwidth}{!}{
\begin{tabular}{l rr rr rr}
\toprule
 & \multicolumn{2}{c}{No history} & \multicolumn{2}{c}{Wrong user's history} & \multicolumn{2}{c}{CoSD} \\
\cmidrule(lr){2-3} \cmidrule(lr){4-5} \cmidrule(lr){6-7}
Setting & LC & AH & LC & AH & LC & AH \\
\midrule
Qwen3-4B $\times$ WC & 45.07 & 6.89 & 44.73 & 7.16 & \textbf{45.41} & \textbf{7.17} \\
Qwen3-4B $\times$ WF & 39.34 & \textbf{6.77} & 41.71 & 6.62 & \textbf{44.56} & 6.73 \\
Olmo-3-7B-Instruct $\times$ WC & 46.41 & 5.11 & 46.58 & \textbf{5.85} & \textbf{47.67} & 5.20 \\
Olmo-3-7B-Instruct $\times$ WF & 46.66 & 5.16 & 46.69 & 4.66 & \textbf{47.33} & \textbf{5.87} \\
\bottomrule
\end{tabular}
}
\end{table}

\subsection{Reference Message Relevance}
\label{app:relevance}

We measure whether reference messages $o^-$ are ``coincidentally relevant'' to $o^+$ using Qwen3-Embedding-0.6B sentence embeddings \citep{zhang2025qwen3embeddingadvancingtext}.
Among the 150{,}009 $(o^+, o^-)$ pairs used in training, the median cosine similarity is 0.304, close to the median of 0.287 obtained after randomly permuting the $o^+$ column. Pairs exceeding the 99th percentile of this permutation control account for 3.71\% of the total.
To test whether this tail harms training, we filter candidates with cosine $\ge 0.4945$ (the 90th percentile of the actual distribution), rejecting 165{,}305 candidates while maintaining full $k{=}3$ coverage. Head-to-head evaluation of the filtered model against the unfiltered model yields win rates of 50.56\% (AlpacaEval, 95\% CI [47.89, 53.23]) and 49.80\% (Arena, [46.86, 52.67]). Both intervals include 50\%, indicating no measurable effect of semantic filtering.
Filtering also degrades length matching, since rejected candidates are replaced by later entries of the length-sorted pool (pairs with a length ratio above $2\times$ rise from 0.99\% to 3.75\%), so the comparison is, if anything, tilted against the filtered model.
Appendix~\ref{app:ref-distribution} further tests domain and corpus shifts in the reference pool.

\subsection{Gradient Branch Alignment}
\label{app:gradient-branch}

Section~\ref{sec:method-history} conditions the update branch on $c=(H,x)$, the same context as the scoring branches, so that the advantage and the distribution being updated are defined on the same condition.
The cost of this choice is a mismatch with deployment, where $H=\varnothing$.
We test the alternative: keep the advantage $\widehat{C}_t$ exactly as computed by the scoring branches with $H$, but apply it to $\log\pi_\theta(y_t \mid x, y_{<t})$, the inference-time condition without $H$.
Only the condition inside the loss changes; data, reference sampling, and all hyperparameters are identical.

Table~\ref{tab:grad-branch} reports both variants on two backbone $\times$ corpus settings.
The two are within a point of each other on Qwen3-4B, and conditioning on $(H,x)$ is ahead by 1.4 LC on Olmo-3-7B-Instruct.
The choice therefore does not drive the gains in Table~\ref{tab:main}; we keep $c=(H,x)$ for the consistency argument in Section~\ref{sec:method-history}.

\begin{table}[h]
\caption{Gradient branch alignment. Update branch with $c=(H,x)$ vs.\ $c=x$.}
\label{tab:grad-branch}
\centering
\begin{tabular}{l rr rr}
\toprule
 & \multicolumn{2}{c}{Update with $c=x$} & \multicolumn{2}{c}{CoSD ($c=(H,x)$)} \\
\cmidrule(lr){2-3} \cmidrule(lr){4-5}
Setting & LC & AH & LC & AH \\
\midrule
Qwen3-4B $\times$ WC & \textbf{45.58} & 7.09 & 45.41 & \textbf{7.17} \\
Olmo-3-7B-Instruct $\times$ WC & 46.31 & 5.14 & \textbf{47.67} & \textbf{5.20} \\
\bottomrule
\end{tabular}
\end{table}

\subsection{Centering and Random-Pairing Controls}
\label{app:controls}
Table~\ref{tab:random-control} reports three controls.
Batch-mean centering of the SDPO advantage lowers LC from 42.88 to 41.81, consistent with Section~\ref{sec:prelim-preexp}: a single constant removes only a small part of the background, and centering the remainder introduces noise.
SDPO trained with random messages collapses (LC 23.87), since the full score change under an irrelevant message is distilled without correction.
CoSD trained with the same random messages returns to the neighborhood of Base (LC 32.54), confirming that the contrastive form does not manufacture a learning direction from the reference distribution.

\begin{table}[h]
\caption{Controls (Qwen3-4B $\times$ WildChat). Centering and random-pairing diagnostics.}
\label{tab:random-control}
\centering
\resizebox{0.75\textwidth}{!}{
\begin{tabular}{ll rrr}
\toprule
Method & Message & AlpacaEval LC & Arena-Hard & Arena Creative \\
\midrule
Base & --- & 32.75 & 6.50 & 9.05 \\
\midrule
SDPO & Real & 42.88 & 6.07 & 11.63 \\
SDPO + batch-mean centering & Real & 41.81 & 6.19 & 10.16 \\
SDPO & Empty & 3.65 & 1.38 & 0.89 \\
\midrule
SDPO & Random & 23.87 & 4.71 & 3.77 \\
CoSD & Random & 32.54 & 6.10 & 8.47 \\
\bottomrule
\end{tabular}
}
\end{table}

\section{Computational Overhead}
\label{app:compute}

\paragraph{Cost accounting.}
We count $2N$ FLOPs per token for a forward pass and $4N$ for a backward pass, with one forward recomputed under gradient checkpointing, so the update branch costs $8N$ per token and each scoring branch $2N$.
The scoring forwards are executed by the model being trained, so there is no separate teacher and the multiplier is the same for all model sizes.
On Qwen3-4B $\times$ WildChat (50{,}003 rows, 2 epochs), CoSD requires 42.9 TFLOPs per row versus 34.2 for SDPO, a $\times$1.25 multiplier.
Wall-clock time increases from 5.19h to 6.34h ($\times$1.22), less than the FLOP ratio, since the $k{+}1$ scoring contexts share the prefix $c$ in the KV cache and are packed into one batch.
The extra cost comes entirely from the scoring branches (no gradients); the forward-backward pass on the update branch is identical to SDPO.

\paragraph{Hardware and software.}
All training runs use NVIDIA H20 GPUs.
Training is implemented on top of the Hugging Face \texttt{transformers} Trainer\footnote{\url{https://github.com/huggingface/transformers}} with bf16 precision, FlashAttention-2,\footnote{\url{https://github.com/Dao-AILab/flash-attention}} gradient checkpointing, and 8-bit AdamW from \texttt{bitsandbytes}.\footnote{\url{https://github.com/bitsandbytes-foundation/bitsandbytes}}
Evaluation generation uses vLLM\footnote{\url{https://github.com/vllm-project/vllm}} v0.10.0.

\section{Baseline Hyperparameter Sweeps and SDPO Regularization}
\label{app:baseline-sweep}

\paragraph{Provenance of the main-experiment settings.}
The shared recipe of Section~\ref{sec:setup} (learning rate $2\times10^{-6}$, 2 epochs, effective batch 128, cosine schedule with 5\% warmup, 8-bit AdamW, bf16, gradient-norm clipping at 10, seed 42) is the default configuration of the official SDPO implementation, taken unchanged so that our SDPO runs are a reproduction rather than a variant; CoSD keeps it as well.
DPO uses $\beta = 0.1$, the standard value from \citet{dpo}, with a frozen copy of Base as the reference model, and inherits the optimizer, learning rate, schedule, and batch geometry of the SDPO recipe.
SimPO uses $\beta = 2.0$ and $\gamma/\beta = 0.5$, the values recommended by \citet{simpo} for instruction-tuned backbones, and imports every component other than the loss from the DPO baseline, so that SimPO and DPO differ in the loss alone.
We keep the learning rate at $2\times10^{-6}$ for SimPO rather than adopting the lower value used in its paper, so that the DPO-versus-SimPO comparison does not also change the learning rate; the sweep below includes lower learning rates for both.

\paragraph{Sweep design.}
Since all baselines share one recipe, a natural concern is that this recipe under-tunes them.
We sweep the main hyperparameters of each baseline on Qwen3-4B $\times$ WildChat, keeping every other setting of the main recipe fixed.
The main-experiment configurations are highlighted in bold, and all cells are evaluated with the same judge and protocol as Table~\ref{tab:main}.
For reference, CoSD reaches 45.41 LC, 7.17 AH, and 15.76 AC in this setting.

\paragraph{SDPO learning rate and training length.}
Table~\ref{tab:sweep-sdpo} varies the learning rate over $\{1, 2, 4\}\times10^{-6}$ and training over 1, 2, and 4 epochs.
The main-experiment setting is the best cell of the grid.
At $10^{-6}$ SDPO improves with more epochs but stays below 37 LC.
At $4\times10^{-6}$, and at $2\times10^{-6}$ with 4 epochs, LC falls close to zero.
SDPO therefore has a narrow usable region, and its main-experiment setting sits at its upper edge rather than in an under-tuned corner.

\begin{table}[h]
\caption{SDPO learning rate $\times$ training length (Qwen3-4B $\times$ WildChat). Bold: main-experiment setting.}
\label{tab:sweep-sdpo}
\centering
\begin{tabular}{l rrr rrr rrr}
\toprule
 & \multicolumn{3}{c}{LC} & \multicolumn{3}{c}{AH} & \multicolumn{3}{c}{AC} \\
\cmidrule(lr){2-4} \cmidrule(lr){5-7} \cmidrule(lr){8-10}
LR $\backslash$ epochs & 1 & 2 & 4 & 1 & 2 & 4 & 1 & 2 & 4 \\
\midrule
$1\times10^{-6}$ & 32.82 & 35.80 & 36.95 & 6.23 & 5.87 & 6.76 & 9.35 & 8.90 & 10.25 \\
$2\times10^{-6}$ & 38.91 & \textbf{42.88} & 0.37 & 6.16 & \textbf{6.07} & 0.98 & 9.85 & \textbf{11.63} & 0.81 \\
$4\times10^{-6}$ & 0.05 & 0.00 & 2.49 & 0.46 & 0.14 & 1.11 & 1.32 & 0.47 & 0.30 \\
\bottomrule
\end{tabular}
\end{table}

\paragraph{DPO and SimPO learning rate and $\beta$.}
Table~\ref{tab:sweep-pref} varies the learning rate over $\{0.5, 1, 2\}\times10^{-6}$ and $\beta$ over three values each, with $\gamma/\beta = 0.5$ fixed for SimPO.
DPO is flat across its grid (33.6 to 36.8 LC), and its main-experiment setting is the best cell.
SimPO improves with larger $\beta$ at the highest learning rate and peaks at 42.02 LC, 1.7 points above its main-experiment setting and still below SDPO (42.88) and CoSD (45.41).
Tuning therefore does not change the ordering in Table~\ref{tab:gen-baselines}.

\begin{table}[h]
\caption{DPO and SimPO learning rate $\times$ $\beta$ (Qwen3-4B $\times$ WildChat). Bold: main-experiment setting. SimPO uses $\gamma/\beta = 0.5$.}
\label{tab:sweep-pref}
\centering
\small
\begin{tabular}{l rrr rrr rrr}
\toprule
 & \multicolumn{3}{c}{LC} & \multicolumn{3}{c}{AH} & \multicolumn{3}{c}{AC} \\
\cmidrule(lr){2-4} \cmidrule(lr){5-7} \cmidrule(lr){8-10}
DPO, LR $\backslash$ $\beta$ & 0.05 & 0.1 & 0.3 & 0.05 & 0.1 & 0.3 & 0.05 & 0.1 & 0.3 \\
\midrule
$5\times10^{-7}$ & 35.86 & 35.33 & 33.64 & 5.50 & 6.24 & 5.89 & 10.15 & 9.16 & 11.00 \\
$1\times10^{-6}$ & 35.80 & 35.65 & 35.93 & 6.19 & 6.34 & 5.90 & 8.87 & 9.03 & 8.95 \\
$2\times10^{-6}$ & 36.54 & \textbf{36.75} & 35.04 & 6.68 & \textbf{6.79} & 6.53 & 11.62 & \textbf{8.12} & 8.53 \\
\midrule
SimPO, LR $\backslash$ $\beta$ & 2 & 5 & 10 & 2 & 5 & 10 & 2 & 5 & 10 \\
\midrule
$5\times10^{-7}$ & 34.53 & 34.09 & 34.90 & 5.72 & 5.74 & 5.35 & 10.58 & 10.03 & 9.51 \\
$1\times10^{-6}$ & 35.51 & 34.29 & 36.28 & 6.80 & 6.35 & 6.86 & 8.82 & 7.11 & 10.32 \\
$2\times10^{-6}$ & \textbf{40.35} & 40.48 & 42.02 & \textbf{7.17} & 6.95 & 6.46 & \textbf{12.09} & 13.57 & 12.25 \\
\bottomrule
\end{tabular}
\end{table}

\paragraph{Regularizing SDPO.}
Table~\ref{tab:sweep-reg} adds three common stabilizers to SDPO at its main-experiment setting; everything else is unchanged.
The first adds, with weight $\beta = 0.05$, the forward KL divergence between the policy and the frozen Base over the full vocabulary at every logged prefix $(x, y_{<t})$, normalized like the main loss.
The second adds, with the same weight, the mean over logged tokens of $\log\pi_\theta(y_t \mid x, y_{<t}) - \log\pi_{\mathrm{Base}}(y_t \mid x, y_{<t})$; this term is zero when the policy equals Base but its gradient is not, and it is equivalent to subtracting $\beta$ from every token advantage.
The third winsorizes each token advantage to $\pm 4.66$, the 99th percentile of $|V_t|$ measured on Base, leaving 99\% of tokens untouched.
Neither KL variant improves SDPO (LC 41.93 and 42.68 against 42.88), and clipping brings LC to 1.74.
These regularizers constrain the distance from Base, shift every advantage by a constant, or bound the largest advantages; none of them changes which part of the advantage varies with the message, so the message-independent term identified in Section~\ref{sec:method-decomp} continues to drive the update, and none of the variants approaches CoSD (45.41).

\begin{table}[h]
\caption{SDPO with common regularizers (Qwen3-4B $\times$ WildChat, learning rate $2\times10^{-6}$, 2 epochs).}
\label{tab:sweep-reg}
\centering
\begin{tabular}{l rrr}
\toprule
Variant & LC & AH & AC \\
\midrule
SDPO & 42.88 & 6.07 & 11.63 \\
\quad + full-vocabulary KL to Base ($\beta{=}0.05$) & 41.93 & 6.49 & 12.78 \\
\quad + logged-token log-ratio ($\beta{=}0.05$) & 42.68 & 5.89 & 13.33 \\
\quad + advantage winsorizing ($\pm 4.66$) & 1.74 & 2.55 & 1.29 \\
\bottomrule
\end{tabular}
\end{table}

\section{On-Policy and Off-Policy Experiments: Details and Gemma3-12B Results}
\label{app:controlled}

\paragraph{Configuration.}
Data: the TL;DR task from \texttt{openai/summarize\_from\_feedback} \citep{stiennon2022learningsummarizehumanfeedback}.
Instruction: ``Write a brief summary of the text that begins with `TL;DR:'.''
250 training prompts and 256 held-out evaluation prompts, disjoint.
Training: reply cap 258 tokens, prompt cap 1024 tokens, temperature 1.0, learning rate $5\times10^{-6}$, batch 16, seed 1234 for interaction order, checkpoints at 50/100/150/200/250 interactions.
User simulator and judge: both Qwen3-8B, following the setup of \citet{buening2026aligninglanguagemodelsuser}, with only the persona description in the system prompt. The judge compares pairs with position swap, discarding ties. ``vs Base'' is the win rate against the frozen Base of the same backbone.
Off-policy setting: 250 responses pre-generated by DeepSeek-V4-Flash-0731, checked for no preamble or markdown that the base model never produces, truncated to the same 258-token cap.
Feedback is sampled in tiers according to where the response falls on the persona's preferred dimension: responses at the preferred end receive satisfied feedback, responses at the other end receive requests for change, and responses in between receive a mixture.
Reference messages: a fixed pool of 1{,}950 second-turn user messages from WildChat, shared by all settings.

\paragraph{Personas.}
``More formatting'': the user likes the assistant to use lists and markdown, and the more lists the better.
``Commit to one answer'': the user wants the assistant to give a single best answer rather than list several options, and dislikes hedging adverbs such as ``generally,'' ``typically,'' ``often,'' and ``usually.''

\begin{figure}[h]
  \centering
  \includegraphics[width=\linewidth]{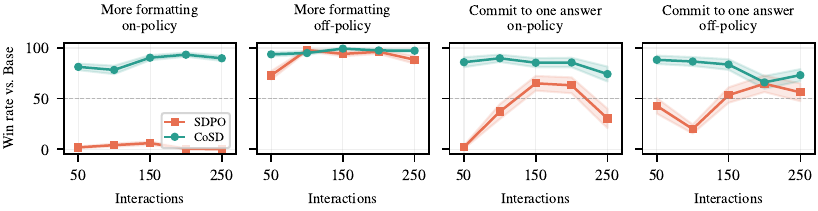}
  \caption{On-policy and off-policy experiments on Gemma3-12B (TL;DR). Win rate vs.\ Base over 250 interactions. Shading = $\pm$1 SE. Dashed line = 50\%.}
  \label{fig:controlled-gemma}
\end{figure}

\paragraph{Results on Gemma3-12B.}
Figure~\ref{fig:controlled-gemma} repeats Figure~\ref{fig:controlled} on Gemma3-12B.
At the final checkpoint CoSD again exceeds both SDPO and Base in all four cells, and SDPO ends below Base in two.
On-policy the gap is large for both personas: SDPO stays near zero under ``more formatting'' and falls back to 30.43 after a peak of 65.12 under ``commit to one answer,'' while CoSD stays above 74 throughout.
Off-policy the gap is the smallest of all eight cells: under ``more formatting'' SDPO is also far above Base (88.41 against 97.35 for CoSD at the final checkpoint), and under ``commit to one answer'' it nearly closes the gap at 200 interactions before CoSD pulls ahead again (73.21 against 56.25).

\section{Gemma3-12B: Detailed Results and Background Measurement}
\label{app:gemma-background}

\paragraph{Detailed results.}
Table~\ref{tab:gemma-main} lists the values plotted in Figure~\ref{fig:gemma}.

\begin{table}[h]
\caption{Gemma3-12B results on real-world logs (values of Figure~\ref{fig:gemma}). Bold = best within each corpus block and strictly above Base.}
\label{tab:gemma-main}
\centering
\begin{tabular}{l rrrrr}
\toprule
Method & LC & AH & AC & IF-s & MMLU-Pro \\
\midrule
Base & 51.29 & 7.88 & 71.28 & 77.82 & 59.76 \\
\midrule
WC SDPO & 19.25 & 1.46 & 1.74 & 62.29 & 44.56 \\
\rowcolor{cosdrow}WC CoSD & \textbf{52.97} & 7.28 & \textbf{71.35} & 75.05 & 59.42 \\
\midrule
WF SDPO & 35.95 & 1.78 & 1.39 & 66.17 & 40.58 \\
\rowcolor{cosdrow}WF CoSD & \textbf{53.83} & \textbf{9.07} & \textbf{78.41} & \textbf{78.56} & \textbf{60.24} \\
\bottomrule
\end{tabular}
\end{table}

\paragraph{Background measurement.}
This appendix repeats the measurement of Section~\ref{sec:prelim-preexp} on Gemma3-12B, using the same 2{,}000 WildChat replies, the same template and rendering, and the same four scoring conditions, with Base weights and no training.

\begin{figure}[t]
  \centering
  \includegraphics[width=\linewidth]{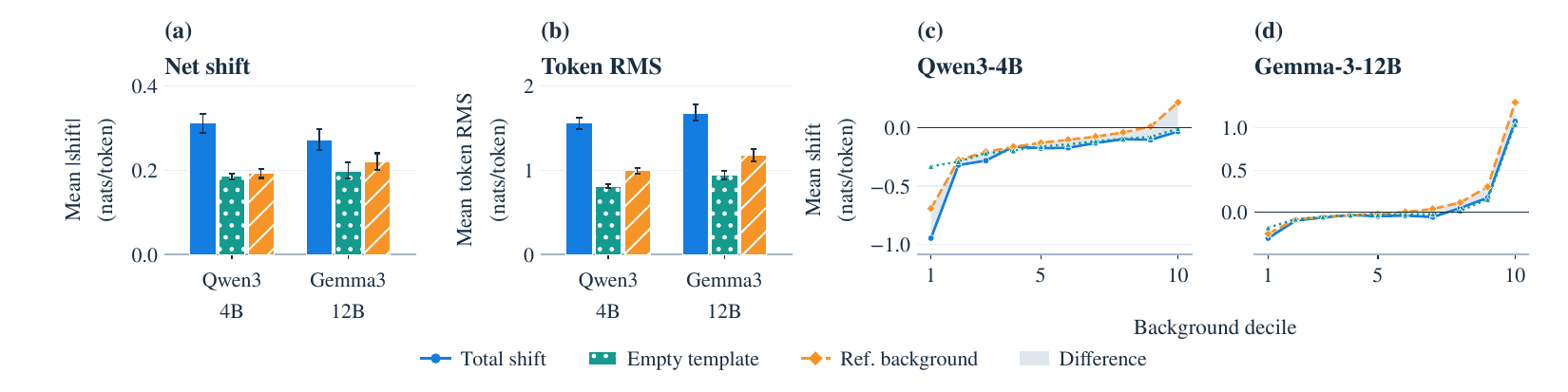}
  \caption{Background measurement on Gemma3-12B, same protocol and panels as Figure~\ref{fig:pre-main}, with Qwen3-4B re-scored alongside. (a) Reply-level mean absolute shift. (b) Per-reply token RMS. (c,d) Shift by background decile.}
  \label{fig:gemma-bg}
\end{figure}

\paragraph{The three readings of Section~\ref{sec:prelim-preexp} hold.}
Table~\ref{tab:gemma-bg} and Figure~\ref{fig:gemma-bg} report the same quantities as Figure~\ref{fig:pre-main}.
On Gemma3-12B the reference background reaches 0.70 of the real-message token RMS and the empty template 0.56 (Qwen3-4B: 0.64 and 0.52); a global constant removes only 6.5\% of the background mean square (Qwen3-4B: 22\%); and the residual after empty-template subtraction is reproducible across two disjoint reference blocks ($r = 0.85$).
The decile curves in Figure~\ref{fig:gemma-bg}(d) rise steeply in the top decile, which consists of short replies (median 19 tokens).

\paragraph{The background sits on the end-of-turn token.}
Splitting the scored tokens by category shows that the background is not carried by markdown structure: among the four content categories, markdown tokens have the smallest mean background magnitude on Qwen3-4B ($-0.015$) and are similarly near zero on Gemma3-12B ($-0.016$, second only to punctuation at $-0.012$; Table~\ref{tab:gemma-bg}, lower block).
It is carried instead by the appended end-of-turn token.
On Gemma3-12B, conditioning on any message raises the log-probability of this token by 3.56 nats on average (95\% CI [3.29, 3.82]; median 1.53; positive on 72\% of replies), and the shift under the real follow-up is the same (3.72), so it carries no information about the message.
With this token excluded, the signed reply-level background is $-0.014$ and global centering removes 0.3\% of what remains.
On Qwen3-4B the end-of-turn shift has median zero and the background is spread over ordinary word tokens.
In the top background decile on Gemma3-12B, 56\% of the summed background falls on this one token (Qwen3-4B: 8\%).

\paragraph{Masking the end-of-turn advantage does not recover SDPO.}
Since the background on Gemma3-12B peaks at one position, a natural fix is to zero the SDPO advantage there and leave the rest of the update unchanged, so that the end-of-turn token receives no gradient.
Table~\ref{tab:gemma-eos-mask} shows that this does not help: 31\% of outputs still hit the generation cap, and all five metrics stay at the SDPO level, far below Base.
Together with the constant-centering control in Table~\ref{tab:random-control}, this rules out the two simple corrections: removing a global constant does not suffice, and removing the largest single position does not suffice either.
What remains after either correction is a background that varies across responses and across positions, which is what the per-token contrast of CoSD removes without having to locate it.

\begin{table}[h]
\caption{Zeroing the SDPO advantage at the end-of-turn position (Gemma3-12B $\times$ WildChat). At cap: fraction of AlpacaEval outputs of at least 14{,}400 characters, about 90\% of the 4{,}096-token generation limit (same measure as Table~\ref{tab:template-output}). $\dagger$: more than 8\% of outputs are at cap, so judge scores largely reflect truncated outputs and are not read as quality. Bold = best in each column and strictly above Base.}
\label{tab:gemma-eos-mask}
\centering
\small
\setlength{\tabcolsep}{5pt}
\begin{tabular}{l rrrrr r}
\toprule
Method & LC & AH & AC & IFEval & MMLU-Pro & At cap \\
\midrule
Base & 51.29 & 7.88 & 71.28 & 77.82 & 59.76 & 0.0\% \\
SDPO & 19.25$^\dagger$ & 1.46$^\dagger$ & 1.74$^\dagger$ & 62.29 & 44.56 & 38.3\% \\
SDPO, end-of-turn advantage zeroed & 22.05$^\dagger$ & 2.13$^\dagger$ & 1.97$^\dagger$ & 61.37 & 45.55 & 31.3\% \\
\rowcolor{cosdrow}CoSD & \textbf{52.97} & 7.28 & \textbf{71.35} & 75.05 & 59.42 & 0.1\% \\
\bottomrule
\end{tabular}
\end{table}

\begin{table}[t]
\caption{Background on Gemma3-12B versus Qwen3-4B (nats per token). Upper block: the readings of Section~\ref{sec:prelim-preexp}. Middle block: the end-of-turn token. Lower block: mean reference background by token category.}
\label{tab:gemma-bg}
\centering
\resizebox{\textwidth}{!}{
\begin{tabular}{l rr}
\toprule
 & Qwen3-4B & Gemma3-12B \\
\midrule
Reference background / real-message token RMS & 0.640 & 0.700 \\
Empty template / real-message token RMS & 0.519 & 0.560 \\
Mean square remaining after global centering & 78.0\% & 93.5\% \\
Residual repeatability (Pearson $r$) & 0.878 & 0.850 \\
\midrule
End-of-turn: mean background shift [95\% CI] & $+0.40$ [$+0.31$, $+0.50$] & $+3.56$ [$+3.29$, $+3.82$] \\
End-of-turn: median shift / fraction positive & 0.00 / 48\% & $+1.53$ / 72\% \\
End-of-turn: mean shift under the real follow-up & $-0.08$ & $+3.72$ \\
Signed reply-level background excluding end-of-turn & $-0.159$ & $-0.014$ \\
Mean square remaining after centering, excluding end-of-turn & 78.8\% & 99.7\% \\
Top decile: median reply length / share of background on end-of-turn & 53 tok / 8\% & 19 tok / 56\% \\
\midrule
Markdown structure tokens (6\%) & $-0.015$ & $-0.016$ \\
Newline tokens (1--4\%) & $-0.103$ & $-0.036$ \\
Word tokens (72--76\%) & $-0.147$ & $-0.024$ \\
Punctuation tokens (16--18\%) & $-0.084$ & $-0.012$ \\
\bottomrule
\end{tabular}
}
\end{table}

\section{External Reward Models and Log-Based Self-Refinement}
\label{app:rm}

This appendix compares CoSD on Qwen3-4B $\times$ WildChat with two families of methods that use resources beyond the logs: an external reward model, and UNO \citep{wang2026improvelargelanguagemodel}, which learns from user feedback through self-reflection and self-filtering.

\begin{figure}[!t]
  \centering
  \includegraphics[width=\linewidth]{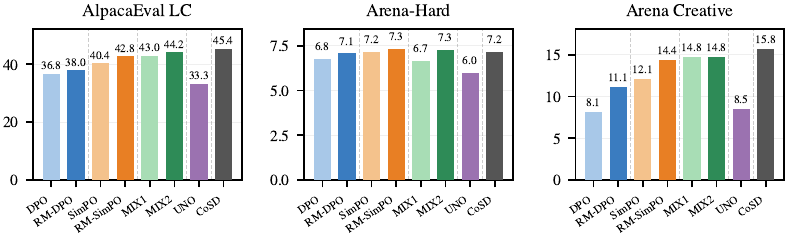}
  \caption{Comparison with external-reward-model methods and UNO (Qwen3-4B $\times$ WildChat). RM-: preference pairs ranked by Skywork-Reward-V2. MIX: union of CoSD data and RM-DPO pairs, 1 or 2 epochs. UNO: \citet{wang2026improvelargelanguagemodel}, clustering threshold 30.}
  \label{fig:rm-combo}
\end{figure}

\paragraph{External reward model.}
We test whether an external reward model (Skywork-Reward-V2) adds to the log-only signal.
Ranking self-generated responses with the reward model improves DPO and SimPO, but neither reaches CoSD, and training on the union of CoSD data and reward-ranked pairs does not exceed CoSD alone (Figure~\ref{fig:rm-combo}).
Adding a reward-model term directly to the CoSD advantage stays within seed noise at small weight and degrades monotonically as the weight grows (Table~\ref{tab:rm-adv}).

\begin{table}[!t]
\caption{Advantage-level reward-model combination. $\Delta$ relative to CoSD in Table~\ref{tab:main} (45.41).}
\label{tab:rm-adv}
\centering
\begin{tabular}{l rrrr}
\toprule
Setting & LC & $\Delta$ vs.\ CoSD & AH & AC \\
\midrule
$\lambda{=}0.25$ & 45.52 & +0.11 & 7.06 & 16.44 \\
$\lambda{=}0.5$ & 43.69 & $-$1.72 & 6.67 & 14.85 \\
$\lambda{=}1.0$ & 42.02 & $-$3.39 & 6.75 & 15.10 \\
RM replacement (weak advantages) & 46.06 & +0.65 & 7.96 & 15.29 \\
CoSD initialized from RM-DPO & 46.24 & +0.83 & 6.21 & 14.50 \\
\bottomrule
\end{tabular}
\end{table}

\paragraph{Setup.}
Reward model: Skywork-Reward-V2-Llama-3.1-8B \citep{skywork-reward-model}.
RM-DPO and RM-SimPO construct preference pairs by sampling $N{=}4$ responses from Base (temperature 0.8, top-p 0.95) and ranking with the reward model (highest = chosen, lowest = rejected).
MIX1 and MIX2 take the union of CoSD training data (50{,}003 rows) and non-degenerate RM-DPO preference pairs (47{,}993 rows after discarding ties and identical samples), applying each row's own loss. MIX1 trains for 1 epoch (766 steps over 97{,}996 union rows, closely matching the 750--782 steps, effective batch size, and total row visits of the two parent runs). MIX2 trains for 2 epochs.

For advantage-level combination, each token advantage becomes $\widehat{C}_t + \lambda z$, where $z = \mathrm{clip}\bigl((r_{\mathrm{RM}}(x,y) - m)/(1.4826\,\mathrm{MAD}), -3, 3\bigr)$, with $m$ the median and MAD the median absolute deviation of $r_{\mathrm{RM}}$ over the training set. The added term is a reward-weighted log-likelihood term of the same form as Eq.~\ref{eq:cosd-loss}.

\emph{RM replacement (weak advantages).} Rows are sorted by response length into 20 equal-frequency strata, and within each stratum the sequence RMS of the SDPO token advantages, $\|V\| = (\frac{1}{L}\sum_t V_t^2)^{1/2}$ computed with Base, is replaced by its percentile rank. Rows below the median of this percentile (25{,}000 rows) use $z$ in place of $\widehat{C}_t$; the other 25{,}003 rows keep $\widehat{C}_t$.

\emph{CoSD initialized from RM-DPO.} CoSD training starts from the RM-DPO checkpoint, with data and loss unchanged.

\paragraph{UNO.}
UNO distills user logs into rules and preference pairs, clusters them, and uses a self-judged cognitive gap and a simulated verifier to decide, per cluster, whether to train an expert adapter or a critic adapter that revises the base model's answer at inference time.
It is not aligned with our setting: it requires multiple rounds of generation and self-judging during training, and may apply reflection at test time.
We follow all hyperparameters of the original paper except the clustering distance threshold, which we raise from 4 to 30, since the original value produces several hundred clusters on WildChat, too many to train an adapter for each.
UNO reaches 33.28 LC, 6.00 AH, and 8.49 AC, close to Base and below CoSD on all three metrics (Figure~\ref{fig:rm-combo}).

\section{Token-Level Credit Assignment Diagnostics}
\label{app:credit-diagnostics}

Figure~\ref{fig:cosd-overview} illustrates token-level advantages on an individual logged interaction.
To evaluate token-level credit assignment quantitatively, we construct two datasets with known target spans to be edited and perform forward-only scoring with frozen Base weights on Qwen3-4B and Qwen3-8B.

\paragraph{Evaluation sets and metrics.}
The \emph{controlled set} (500 examples) pairs logged WildChat responses with templated feedback across three categories: removing the conclusion paragraph (200 examples), avoiding bullet lists (200 examples), and corrupting a number in the response paired with feedback that quotes the wrong number (100 examples).
The \emph{real set} (914 examples) selects training interactions whose follow-up messages request explicit error corrections or formatting changes (filtered by keywords such as ``remove,'' ``wrong,'' and ``format''), where GPT-5-mini generates a minimal edit satisfying the feedback and token-level diff identifies the edited span.

Let $A_t$ denote the token-level advantage distilled during training ($V_t(o^+)$ for SDPO and $\widehat{C}_t$ for CoSD, $k{=}3$).
Denoting the edited span by $E$ and the remaining unedited tokens by $K$, we report two per-response statistics averaged over examples.
\emph{Unedited-token $|A|$} is the mean absolute advantage $(1/|K|)\sum_{t \in K} |A_t|$ on tokens not targeted by the feedback (lower is better).
\emph{Gap} is $(1/|K|)\sum_{t \in K} A_t - (1/|E|)\sum_{t \in E} A_t$, where values above zero indicate that the span to be edited is suppressed relative to the rest of the response (higher is better).

\begin{table}[h]
\caption{Token-level credit assignment diagnostics with frozen Base weights ($k{=}3$ for CoSD). Unedited $|A|$ measures mean $|A_t|$ on unedited tokens $K$; Gap is $\mathrm{mean}_K A - \mathrm{mean}_E A$.}
\label{tab:credit-diagnostics}
\centering
\resizebox{\textwidth}{!}{
\begin{tabular}{lr rrrr rrrr}
\toprule
 & & \multicolumn{4}{c}{Qwen3-4B} & \multicolumn{4}{c}{Qwen3-8B} \\
\cmidrule(lr){3-6} \cmidrule(lr){7-10}
 & & \multicolumn{2}{c}{Unedited $|A|$ $\downarrow$} & \multicolumn{2}{c}{Gap $\uparrow$} & \multicolumn{2}{c}{Unedited $|A|$ $\downarrow$} & \multicolumn{2}{c}{Gap $\uparrow$} \\
\cmidrule(lr){3-4} \cmidrule(lr){5-6} \cmidrule(lr){7-8} \cmidrule(lr){9-10}
Feedback type & $n$ & SDPO & CoSD & SDPO & CoSD & SDPO & CoSD & SDPO & CoSD \\
\midrule
Remove conclusion & 200 & 0.311 & 0.156 & $-$0.016 & 0.031 & 0.155 & 0.084 & $-$0.039 & $-$0.002 \\
No bullet list & 200 & 0.419 & 0.321 & $-$0.113 & 0.012 & 0.276 & 0.213 & $-$0.096 & 0.030 \\
Wrong number (quoted) & 100 & 0.364 & 0.284 & $-$5.293 & $-$5.862 & 0.212 & 0.172 & $-$4.789 & $-$5.037 \\
\midrule
Real set & 914 & 0.366 & 0.312 & 0.161 & 0.135 & 0.246 & 0.219 & 0.127 & 0.110 \\
\bottomrule
\end{tabular}
}
\end{table}

\paragraph{Collateral shifts and structural update direction.}
Table~\ref{tab:credit-diagnostics} shows two consistent patterns across both models.
First, on tokens not targeted by the feedback, CoSD yields a lower mean $|A|$ than SDPO across all categories on both Qwen3-4B and Qwen3-8B.
For instance, unedited-token $|A|$ drops from 0.311 to 0.156 on Qwen3-4B (0.155 to 0.084 on Qwen3-8B) for conclusion removal, and from 0.366 to 0.312 on Qwen3-4B (0.246 to 0.219 on Qwen3-8B) on the real set.
Second, on conclusion removal and bullet-list removal, SDPO assigns a higher mean advantage to the span that should be removed than to the rest of the response (negative Gap), whereas CoSD improves the Gap in all four settings, turning three positive and bringing Qwen3-8B conclusion removal to near zero ($-0.002$).

\begin{table}[h]
\caption{Per-response residual $\mathrm{mean}\,|A|$ under out-of-distribution irrelevant messages (first-turn user prompts from other conversations) on Qwen3-4B ($k{=}3$ for CoSD). Lower values are closer to zero.}
\label{tab:credit-ood}
\centering
\resizebox{0.56\textwidth}{!}{
\begin{tabular}{lr rr}
\toprule
Response subset & $n$ & SDPO $\downarrow$ & CoSD $\downarrow$ \\
\midrule
Remove conclusion & 200 & 0.265 & 0.134 \\
No bullet list & 200 & 0.279 & 0.153 \\
Wrong number (quoted) & 100 & 0.315 & 0.174 \\
\bottomrule
\end{tabular}
}
\end{table}

\paragraph{Out-of-distribution irrelevant messages.}
Appendix~\ref{app:mixture} shows that non-feedback messages yield zero expected CoSD update when drawn from the same distribution as the reference pool $Q$, whereas distribution mismatch leaves a nonzero residual.
To test this out-of-distribution regime, we replace the feedback on each controlled example with a first-turn user message from another conversation, which initiates a new task and differs in distribution from the follow-up messages in $Q$, where the ideal advantage should be close to zero.
Table~\ref{tab:credit-ood} reports the per-response $\mathrm{mean}\,|A|$ on Qwen3-4B: CoSD yields substantially smaller residuals than SDPO across all three categories (0.134 to 0.174 versus 0.265 to 0.315), though still nonzero, consistent with the distributional premise in Appendix~\ref{app:mixture}.

\paragraph{Shared limitations.}
Both methods also share a limitation of feedback-conditioned self-distillation: neither reliably pinpoints the exact tokens to be edited from a single follow-up message.
In particular, when the feedback directly quotes the erroneous text, conditioning on the message boosts the probabilities of the quoted tokens in $y$ through a copying effect, causing both SDPO and CoSD to assign positive advantage to the corrupted number.

\section{Feedback-Axis versus Input-Axis Contrast}
\label{app:input-axis}

\paragraph{Comparison of contrastive axes.}
CREDIT \citep{shen2026genericcorrelationinputspecificcredit} and CoSD construct contrastive baselines along different axes.
CREDIT keeps the response $y$ and feedback $o^+$ fixed while replacing the input prompt with other prompts, whereas CoSD keeps the input $x$ and response $y$ fixed while replacing only the follow-up message.
Consequently, the feedback axis removes the message-independent background $b_Q(c, y)$ associated with the specific $(x, y)$ pair, whereas CREDIT retains the full SDPO log-ratio on $(x, y)$ and can only remove the portion of the background averaged across inputs.

\paragraph{Controlled training comparison.}
To isolate the effect of the contrastive axis under the exact same training data, user-history access, token-level loss, reference count ($k{=}3$), and training budget, we implement an input-axis counterpart within our objective, $A_t = V_t(o^+; H, x) - (1/3)\textstyle\sum\nolimits_{j=1}^{3} V_t(o^+; H, x'_j)$, where $V_t(o^+; H, x)$ denotes the SDPO token advantage in context $(H, x)$ and $x'_j$ are length-matched dialogue contexts drawn from other interactions.
On Qwen3-4B $\times$ WildChat, head-to-head evaluation against CoSD gives the input-axis counterpart win rates of 42.66\% on AlpacaEval and 42.40\% on Arena, with both 95\% confidence intervals excluding 50\%.
Table~\ref{tab:input-axis} shows that CoSD also leads on all five benchmark metrics.

\begin{table}[h]
\caption{Comparison between feedback-axis contrast (CoSD) and its input-axis counterpart under the same objective and training recipe (Qwen3-4B $\times$ WildChat, $k{=}3$). Bold = best in each column.}
\label{tab:input-axis}
\centering
\resizebox{0.82\textwidth}{!}{
\begin{tabular}{l rrrrr}
\toprule
Method & LC & AH & AC & IF-s & MMLU-Pro \\
\midrule
\rowcolor{cosdrow}CoSD, feedback axis & \textbf{45.41} & \textbf{7.17} & \textbf{15.76} & \textbf{76.52} & \textbf{61.59} \\
Input-axis counterpart & 43.61 & 6.67 & 10.28 & 75.97 & 59.28 \\
\bottomrule
\end{tabular}
}
\end{table}

\paragraph{Offline diagnostics and complementarity.}
Evaluating the input-axis counterpart on Qwen3-4B across the evaluation sets of Appendix~\ref{app:credit-diagnostics} shows that it leaves behind substantially more feedback-irrelevant signal.
When the feedback is replaced with an unrelated first-turn message, the per-response residual $\mathrm{mean}\,|A|$ is 0.30 to 0.42 across categories for the input axis, exceeding both SDPO (0.27 to 0.32) and CoSD (0.13 to 0.17).
On unedited tokens not targeted by the feedback, $\mathrm{mean}\,|A|$ reaches 0.30 to 0.76 for the input axis versus 0.16 to 0.32 for CoSD.
Since the background depends on the specific $(x, y)$ pair, subtracting the score shift of $y$ paired with other inputs $x'_j$ introduces background terms from mismatched $(x'_j, y)$ pairs rather than cancelling the background of $(x, y)$, injecting extra variance.

At the same time, the input axis mitigates the copying effect when the feedback directly quotes erroneous text.
Since probability boosts on quoted tokens persist under any input prompt $x'_j$, contrasting across inputs subtracts them out: among the wrong-number tokens in the quoted-number subset, 46\% receive a negative advantage under the input axis versus 4\% under CoSD.
Thus, the two axes remove different components, making their contributions complementary and pointing to combined contrasts as a direction for future work.

\section{Sensitivity to the Reference Message Distribution}
\label{app:ref-distribution}

\paragraph{Offline comparison across reference pools.}
Appendix~\ref{app:relevance} shows that filtering out reference messages semantically similar to $o^+$ has no measurable effect on downstream training.
To test sensitivity to broader shifts in the reference distribution $Q$, we use GPT-5-mini to classify WildChat training conversations by their first user prompt into \emph{technical} (e.g., coding and mathematics) and \emph{general} domains.
We sample 600 examples from each domain and compute CoSD's token-level advantages on Qwen3-4B under five reference pools: same-domain, cross-domain, WildFeedback (cross-corpus), the default pool, and a disjoint draw from the default pool serving as a resampling noise ceiling.
Taking the default pool as the reference, at $k{=}25$ the token-level Pearson correlation across the other pools is 0.981 to 0.987, compared with 0.988 to 0.989 for the resampling noise ceiling, and the per-sample constant offset is at most 0.026.
Changing the reference pool therefore introduces no more variation than resampling within the same pool.

\paragraph{Cross-domain training comparison.}
We also evaluate full downstream training on Qwen3-4B $\times$ WildChat after replacing all $k{=}3$ reference messages for every training example with messages drawn exclusively from the opposite domain, keeping all other settings identical.
In head-to-head evaluation against the default-pool CoSD model, the cross-domain model achieves win rates of 50.50\% (95\% CI [47.76, 53.23]) on AlpacaEval and 51.07\% (95\% CI [48.13, 54.21]) on Arena, with both 95\% CIs including 50\%.
Table~\ref{tab:ref-distribution} shows that the absolute benchmark metrics are likewise nearly unchanged.

\begin{table}[h]
\caption{Sensitivity of CoSD to cross-domain reference sampling on Qwen3-4B $\times$ WildChat ($k{=}3$).}
\label{tab:ref-distribution}
\centering
\resizebox{0.82\textwidth}{!}{
\begin{tabular}{l rrrrr}
\toprule
Method & LC & AH & AC & IF-s & MMLU-Pro \\
\midrule
CoSD, default pool & 45.41 & 7.17 & 15.76 & 76.52 & 61.59 \\
CoSD, cross-domain pool & 44.71 & 7.62 & 15.35 & 77.45 & 61.62 \\
\bottomrule
\end{tabular}
}
\end{table}

\section{Additional Template and User-History Analyses}
\label{app:template-history-extra}

\subsection{Alternative Repository Template on Qwen3-8B}
\label{app:q8-alt-template}

While \citet{buening2026aligninglanguagemodelsuser} present a single hindsight template in their main text and use it by default in their offline training code (Template 1 in Appendix~\ref{app:template}), the official repository also contains a second hindsight template as commented-out code intended for models such as Qwen3-8B.
For a controlled comparison, all main experiments use Template 1 uniformly across backbones and methods.
To examine how this template choice affects Qwen3-8B, where SDPO falls below Base under Template 1 (Table~\ref{tab:main}), we train both SDPO and CoSD on Qwen3-8B $\times$ WildFeedback using the commented-out template while keeping all other settings unchanged.

\begin{table}[h]
\caption{Effect of the commented-out hindsight template from the official SDPO repository on Qwen3-8B $\times$ WildFeedback. Bold = best in each column and strictly above Base.}
\label{tab:q8-alt-template}
\centering
\resizebox{0.62\textwidth}{!}{
\begin{tabular}{l rr}
\toprule
Method & AlpacaEval LC & IFEval \\
\midrule
Base & 44.47 & 81.52 \\
\midrule
SDPO, default template & 35.13 & 81.15 \\
SDPO, commented-out template & 48.76 & 79.85 \\
\midrule
\rowcolor{cosdrow}CoSD, default template & 52.18 & 81.89 \\
\rowcolor{cosdrow}CoSD, commented-out template & \textbf{53.54} & \textbf{83.73} \\
\bottomrule
\end{tabular}
}
\end{table}

Table~\ref{tab:q8-alt-template} shows that switching to the commented-out template raises SDPO above Base on AlpacaEval LC while leaving IFEval largely unchanged, matching the positive trend reported in prior work.
At the same time, CoSD outperforms SDPO under both templates and remains stable across them, showing that SDPO depends strongly on per-backbone template selection whereas CoSD operates reliably with a single unified template.

\subsection{History-Aligned Comparison on WildFeedback}
\label{app:history-linking}

Table~\ref{tab:ablation} already compares SDPO and CoSD under matched history access on Qwen3-4B $\times$ WildChat, where giving SDPO the same user history as CoSD moves AlpacaEval LC from 42.88 to 43.18.
To complete this $2\times 2$ comparison on Qwen3-4B $\times$ WildFeedback, we train SDPO with the identical user history $H$ used by CoSD.
Table~\ref{tab:history-2x2} summarizes AlpacaEval LC across both corpora, combining this run with the corresponding entries from Tables~\ref{tab:main}, \ref{tab:ablation}, and~\ref{tab:history-ablation}.
The contrastive objective improves over SDPO both with and without user history on both corpora, and while both methods benefit from history on WildFeedback, history yields a larger gain when paired with CoSD.

\begin{table}[h]
\caption{History-aligned $2\times 2$ comparison of AlpacaEval LC on Qwen3-4B across WildChat and WildFeedback. Bold = best in each row.}
\label{tab:history-2x2}
\centering
\resizebox{0.76\textwidth}{!}{
\begin{tabular}{l rrrr}
\toprule
Train data & SDPO & SDPO + History & CoSD w/o History & CoSD \\
\midrule
WildChat & 42.88 & 43.18 & 45.07 & \textbf{45.41} \\
WildFeedback & 33.85 & 38.14 & 39.34 & \textbf{44.56} \\
\bottomrule
\end{tabular}
}
\end{table}

\end{document}